\documentclass[10pt,twocolumn,letterpaper]{article}

\usepackage[pagenumbers]{cvpr} 

\usepackage{multirow}
\usepackage{subcaption}
\usepackage{xspace}

\makeatletter
\renewcommand{\p@subfigure}{}
\makeatother
\newcommand{\method}{DiFeMMAD\xspace}

\usepackage[acronym, nomain]{glossaries}
\glsdisablehyper
\newacronym{vlms}{VLMs}{vision-language models}

\usepackage{amssymb}
\usepackage{pifont}

\newcommand{\cmark}{\text{\ding{51}}}  
\newcommand{\xmark}{\text{\ding{55}}}  
\usepackage{colortbl}   
\usepackage{booktabs}   

\definecolor{cvprblue}{rgb}{0.21,0.49,0.74}
\usepackage[pagebackref,breaklinks,colorlinks,allcolors=cvprblue]{hyperref}

\def\confName{CVPR}
\def\confYear{2027}

\title{Revisiting Few-Shot Multimodal Anomaly Detection \\ without Heuristic Pre- and Post-Processing}

\author{Moritz Aberle \quad Steven Landgraf \quad Markus Ulrich\\
Karlsruhe Institute of Technology\\
{\tt\small \{{moritz.aberle, steven.landgraf, markus.urlich\}@kit.edu}
}}

\begin{document}
\maketitle
\begin{abstract}
   Multimodal anomaly detection from spatially aligned RGB and 3D data has progressed rapidly, but leading methods increasingly depend on hand-engineered steps such as background plane removal, generative augmentation, and class-specific smoothing of anomaly maps. Such steps must be adapted for every new product, dataset, or sensor, which runs against the premise of few-shot, multi-class inspection. We ask how much of this machinery is actually needed. Our analysis shows that these steps aid the localization of a state-of-the-art few-shot method but can inhibit its detection, and that plane removal can delete object parts and push detection on individual classes to near chance. Building on this, we present DiFeMMAD, which applies manifold projection to feature embeddings of RGB and surface normals computed directly from the raw point cloud, trained with multimodal patch pasting that synthesizes defects jointly or independently per modality. With no heuristic preprocessing, no generative augmentation, and a single set of hyperparameters for all classes and datasets, we achieve the best PRO-1\% localization in every 1-, 2-, and 4-shot setting on MVTec 3D-AD and Eyecandies, improving on published results by 14–21 points on MVTec 3D-AD at comparable image-level detection. Code is available at \url{https://github.com/utrhw/DiFeMMAD.git}
\end{abstract}    
\section{Introduction}

Industrial quality inspection increasingly relies on anomaly detection~\cite{bergmann2019mvtecad,liu2024survey}:
models are trained exclusively on defect-free samples~\cite{defard2021padim,roth2022patchcore} and flag deviations from
normality at test time. This training regime is dictated by practice, where defects
are rare, heterogeneous, and costly to annotate, while nominal samples are
abundant. Three further constraints arise on real production lines. First, only a
handful of defect-free reference images may be available for a new product,
motivating \emph{few-shot} anomaly detection~\cite{huang2022regad,jeong2023winclip,li2024promptad}. Second, maintaining a separate
model -- and a separate set of tuning choices -- per product category does not
scale, motivating \emph{multi-class} anomaly detection with a single shared
model~\cite{you2022uniad,Guo_2025_CVPR_dinomaly,ICLR2025_IIPAD,ICLR2026_FoundAD}. Finally, purely RGB-based
inspection can miss geometric defects such as dents or scratches that leave
color and texture intact, which motivates multimodal anomaly detection from
spatially aligned 2D and 3D data \cite{bergmann2022mvtec}.
\begin{figure}[tpb]
    \centering
    \includegraphics[width=\linewidth]{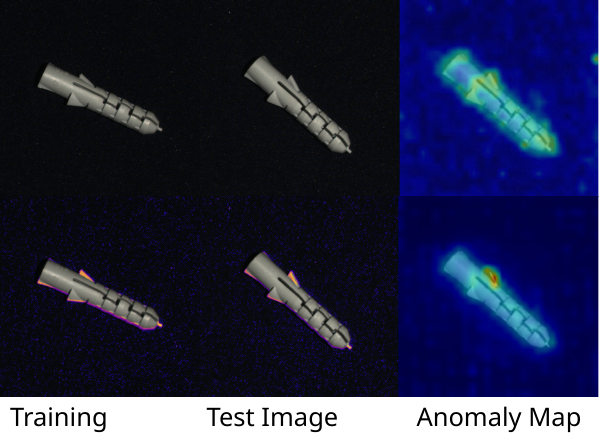}
    \caption{Heuristic preprocessing, such as plane removal, can delete object parts. Object \emph{Dowel} from MVTec 3D-AD \cite{bergmann2022mvtec} without (top) and with (bottom) heuristic preprocessing. Removed object regions are highlighted, leading to false anomaly detections (bottom right) in affected regions. Anomaly scores are color-encoded from blue to red.}
    \label{fig:preprocessing}
\end{figure}

The MVTec 3D-AD dataset \cite{bergmann2022mvtec}, the first to provide aligned
RGB images and single-view point clouds, established this task. Early methods
exploit the alignment in different ways: AST \cite{WACV22_AST} applies a
student-teacher framework to concatenated RGB and projected-depth features,
M3DM \cite{Wang_2023_CVPR} builds memory banks of RGB, point cloud, and fused
features, and CFM \cite{Costanzino_2024_CVPR} maps features across the two
modalities. FIND \cite{Li_2025_ICCV_FIND} showed that the 3D signal is best
exploited not as raw point clouds but as \emph{surface normal} images, which a
standard pretrained RGB encoder can process directly, and CIF \cite{lin2025cif} and CMDS-AD
\cite{cmds-ad} tightened the evaluation to the extreme 1-, 2-, and 4-shot
regimes, countering data scarcity with diffusion-based augmentation of the
training images \cite{Ke_2024_CVPR}. Dinomaly2 \cite{guo2026dinomaly2unifiedframeworkunsupervised}, UniMF \cite{UniMF} and UniMMAD \cite{Zhao_2026_CVPR_UniMMAD} introduced the task of multi-class multimodal anomaly detection, with Dinomaly2 also investigating 4-,8- and 16-shot settings on MVTec 3D-AD and UniMF 1-, 2-, and 4-shot settings.

Along the way, these methods have accumulated a set of \emph{heuristics}:
steps outside the learned model that are tuned to a particular dataset, sensor,
or class. Nearly all mentioned methods \cite{WACV22_AST,Wang_2023_CVPR,Costanzino_2024_CVPR,cmds-ad,lin2025cif,guo2026dinomaly2unifiedframeworkunsupervised,Zhao_2026_CVPR_UniMMAD} share a preprocessing pipeline that fits a carrier plane in the point cloud via RANSAC \cite{ransac} and discards points and pixels within a fixed margin to remove the background. Some methods additionally close holes with morphological operators \cite{WACV22_AST, Zhao_2026_CVPR_UniMMAD, guo2026dinomaly2unifiedframeworkunsupervised} and apply per-class postprocessing such as smoothing of anomaly maps \cite{cmds-ad}. Each step is reasonable in isolation, but together they counteract
the goals of few-shot, multi-class inspection: whatever must be readjusted for every new product, dataset, or sensor does not scale.
\Cref{fig:preprocessing} shows an example where the preprocessing can even induce errors in the data. Parts of the object to be inspected, in this case the object \textit{dowel} from MVTec 3D-AD \cite{bergmann2022mvtec}, lie within the margin of plane removal, and therefore get eroded together with the background. This leads to false-positive downstream detections for samples that were affected differently by the plane removal, which overall reduces the classification performance on \textit{dowel} from 74.0\% to 51.8\% (see \Cref{tab:delta_mvtec3d}).
This raises the question of how far a strong pretrained feature space and a
simple training objective can go without any of these heuristics. \\
We present \emph{\underline{Di}rect \underline{Fe}w-Shot \underline{M}ulti-class \underline{M}ultimodal
\underline{A}nomaly \underline{D}etection} (\method), a framework that deliberately uses none of these heuristics. \method
encodes RGB images and surface normal images with the same frozen DINO
\cite{Caron_2021_ICCV} encoder and trains a single shared vision transformer (ViT) \cite{dosovitskiy2020vit} predictor to
project the features of synthetically abnormal inputs back onto the manifold of
normal features, adopting the manifold-projection principle of FoundAD
\cite{ICLR2026_FoundAD}. Synthetic anomalies are generated by a multimodal
extension of CutPaste \cite{Li_2021_CVPR_cutpaste} that either pastes the same
patch to both modalities -- mimicking defects visible in RGB and 3D, such as
dents -- or pastes independently, mimicking modality-specific defects such as
colorization errors. Surface normals are computed \emph{directly} from the organized
point cloud grid, accelerating data preparation time from several seconds to 0.1\,s per sample. There is no background removal, no plane
fitting, no foreground masking, no generative augmentation, no per-class postprocessing, and a single set of hyperparameters is used.\\
To summarize, our contributions are as follows:

\begin{itemize}
    \item \textbf{An analysis of heuristic pre- and post-processing in multimodal anomaly detection.} We trace plane removal back to its origin, re-run the state-of-the-art few-shot method CMDS-AD without its heuristics, and measure their effect class by class, showing that they can erase object parts and push detection on individual classes to near chance.
    \item \textbf{\method}, which extends manifold projection to RGB and surface normals with a single predictor shared across both modalities and a multimodal CutPaste that synthesizes defects jointly or per modality. Without heuristic pre- or post-processing and with a single set of hyperparameters, it achieves the best PRO-1\% in every 1-, 2-, and 4-shot setting on MVTec 3D-AD and Eyecandies, in both single- and multi-class training.
    \item \textbf{Practical findings:} normals predicted by Marigold v2 cannot replace sensed ones, a shared predictor outperforms late fusion of per-modality models, and the CutPaste feature distance offers a label-free guard against choosing too shallow an encoder layer.
\end{itemize}

\section{Related Work}
\subsection{Multimodal Anomaly Detection and its Preprocessing}
Since MVTec 3D-AD \cite{bergmann2022mvtec} and the synthetic Eyecandies dataset \cite{10.1007/978-3-031-26348-4_27} introduced aligned RGB and 3D data, prior work has explored student-teacher networks \cite{WACV22_AST}, memory banks \cite{Wang_2023_CVPR,chu2023shapeguided}, reverse distillation \cite{Gu24b}, pretraining on simulated depth data \cite{zavrtanik2024cheating}, cross-modal feature mapping \cite{Costanzino_2024_CVPR,Cos26}, and surface normal images processed by standard image encoders \cite{Li_2025_ICCV_FIND}, with few-shot variants evaluating as few as 1, 2, and 4 shots per class \cite{lin2025cif,cmds-ad}.

An early counterpoint to this growing methodological complexity is BTF \cite{horwitz2023btf}, which showed that classical rotation-invariant 3D descriptors combined with color features could outperform the learned 3D methods of the time. BTF also proposed a background-cleaning procedure: it fits a plane with RANSAC \cite{ransac} to points at the image border, removes points close to it, and keeps only the largest remaining cluster. Its benefit was feature-specific: it improved depth-based descriptors, left color features largely unaffected, and had mixed effects on hand-crafted 3D features. Geometric background removal has nevertheless become common in various forms \cite{Wang_2023_CVPR,Costanzino_2024_CVPR,Li24,WACV22_AST,lin2025cif,Li_2025_ICCV_FIND,cmds-ad}, has been complemented by class-specific smoothing of anomaly maps \cite{cmds-ad}, and has been carried over to surface normal inputs \cite{Li_2025_ICCV_FIND,cmds-ad}, where its original purpose of reducing the number of points for 3D feature extraction \cite{Wang_2023_CVPR,Costanzino_2024_CVPR} no longer applies. None of these normal-based methods isolates the effect of this preprocessing in a controlled ablation; we study it in \cref{sec:classwise}.

\subsection{Multi-Class Few-Shot Anomaly Detection}
UniAD \cite{you2022uniad} trains a single unified model on normal samples from multiple categories, a setting now commonly called multi-class anomaly detection. In the few-shot regime, methods based on vision-language models such as WinCLIP \cite{jeong2023winclip} compensate for scarce normal data with language priors, and IIPAD \cite{ICLR2025_IIPAD} unified both settings as multi-class few-shot anomaly detection. FoundAD \cite{ICLR2026_FoundAD} requires no text inputs: a predictor trained on synthetic anomalies projects frozen foundation-model features back onto the manifold of normal features. These methods operate on RGB only. In the multimodal setting, UniMMAD \cite{Zhao_2026_CVPR_UniMMAD} trains a single model on nine datasets using all available training samples. Closest to our setting, Dinomaly2 \cite{guo2026dinomaly2unifiedframeworkunsupervised} trains a model shared across the categories of a dataset with 4 to 16 shots per class, using depth maps preprocessed following AST \cite{WACV22_AST}, and UniMF \cite{UniMF}  addresses one-for-all multimodal detection with 1, 2, and 4 normal samples per category, combining CLIP-based learnable prompts with class-shared feature memory banks. \method operates in the same regime, but uses no vision–language backbone, encodes 3D data as surface normals from the raw point cloud, and projects features with a single shared predictor, requiring no memory banks.

\subsection{Synthetic Anomalies}
Since real defects are unavailable during training, many methods synthesize them. CutPaste \cite{Li_2021_CVPR_cutpaste} pastes patches within an image, DRAEM \cite{zavrtanik2021draem} blends external textures into noise-shaped regions, and 3DSR \cite{zavrtanik2024cheating} synthesizes anomalies by replacing entries of a learned feature codebook. FoundAD \cite{ICLR2026_FoundAD} restricts CutPaste-inspired synthesis to the foreground via threshold-based binarization. For aligned RGB and 3D data, DAS3D \cite{Li24} aligns depth perturbations with RGB texture anomalies and uses modality dropout so that anomalies can occur in only one modality, and BridgeNet \cite{Xia25} generates anomalies in both RGB and depth or in either alone. Our multimodal CutPaste follows the same intuition---a dent alters both appearance and geometry, whereas a discoloration leaves geometry unchanged---but transfers it to RGB and surface normal images with a simple patch-based scheme that pastes jointly or independently per modality, and applies patches to the whole image without foreground masking.
\section{Methodology}
\label{sec:methodology}
\begin{figure*}
\centering
    \includegraphics[width=\textwidth]{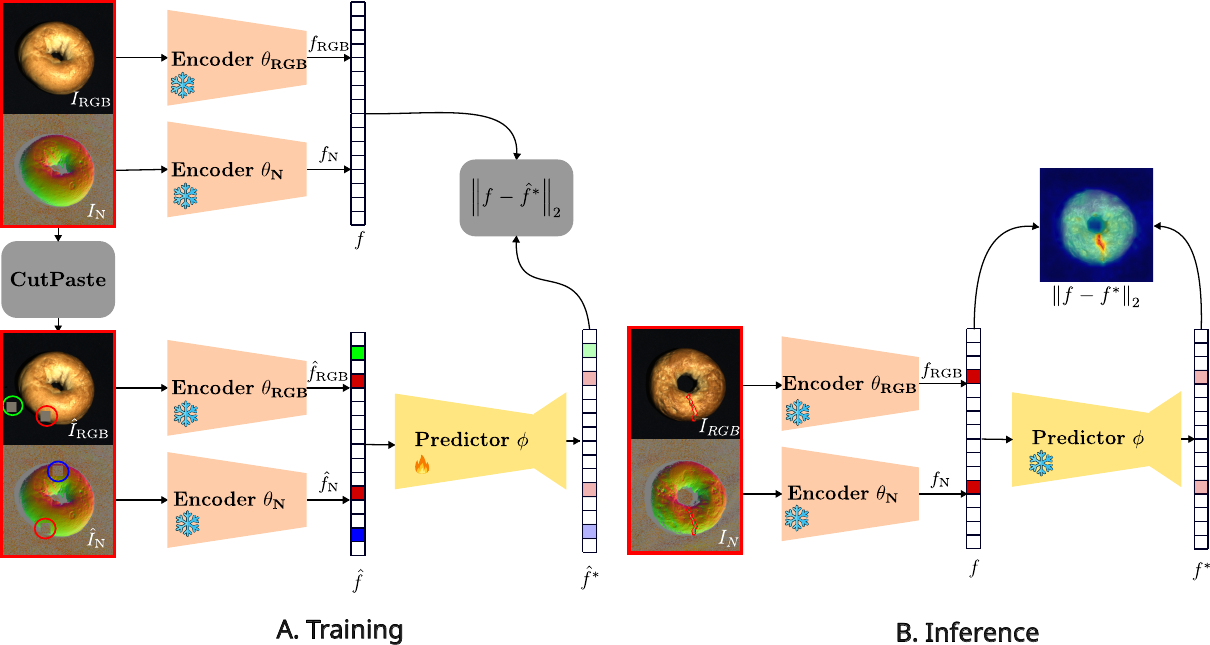}
    \caption{Training and inference of \method. Training: Per-modality and shared CutPaste are emphasized by colored circles, affected patches are colored accordingly. Testing: Real anomaly and affected patches are colored red. }
    \label{fig:method}
\end{figure*}

The general architecture of our few-shot multi-class multimodal anomaly detection framework is presented in \Cref{fig:method}. Our method builds on the manifold-projection approach of FoundAD \cite{ICLR2026_FoundAD}, which we extend from a single RGB pipeline to a multimodal one by adding surface normals, encoded as RGB images, as a second input modality. The architecture consists of a frozen, pretrained DINO \cite{Caron_2021_ICCV} encoder, instantiated as $\theta_{RGB}$ for the RGB image and as $\theta_{N}$ for the surface normal image, and a predictor $\phi$ trained to map the concatenated abnormal features from both modalities back to the manifold of defect-free features. At inference, the magnitude of the changes applied by the predictor defines the anomaly score. The whole pipeline is free of heuristic pre- and post-processing steps, like removing the background or smoothing anomaly maps. In the following, we first summarize the components adopted from FoundAD (\Cref{subsec:preliminaries}), before describing our extensions: the multimodal input representation (\Cref{subsec:normals}), multimodal anomaly synthesis (\Cref{subsec:synthesis}), and the training and inference pipeline (\Cref{subsec:training}).

\subsection{Preliminaries: FoundAD}
\label{subsec:preliminaries}
FoundAD \cite{ICLR2026_FoundAD} performs few-shot multi-class anomaly detection on single RGB images. It employs a frozen, pretrained encoder $\theta$ and trains a predictor $\phi$, consisting of a linear layer to downsample channels, a 6-layer vision transformer, and a linear layer to restore the original channel dimension, effectively creating a bottleneck. The predictor maps the patch features of synthetically abnormal images back to the manifold of defect-free features, which can be interpreted as detecting and correcting abnormal features. For training, CutPaste \cite{Li_2021_CVPR_cutpaste} is applied with a probability of 50\% to defect-free images and restricted to foreground regions obtained by adaptive thresholding; if it is not applied, the abnormal image equals the defect-free image, so the predictor learns both to reproduce normal features and to correct abnormal ones. Before the abnormal features $\hat{f}$ are fed into the predictor, dropout with a rate of 20\% is applied independently of CutPaste, producing the corrected features $\hat{f}^* = \phi(\hat{f})$. The $L_2$ distance between the corrected features and the features $f$ of the original defect-free image defines the training loss,
\begin{equation}
    L = \left\|f - \hat{f}^*\right\|_2.
    \label{eq:foundad_loss}
\end{equation}
At inference, the anomaly score is computed as the $L_2$ distance between the original and the corrected patch features.
\subsection{Multimodal Input Representation}
\label{subsec:normals}
The two datasets used in our experiments differ in how surface normals are obtained. Eyecandies \cite{10.1007/978-3-031-26348-4_27} provides surface normals alongside the RGB image, whereas MVTec 3D-AD \cite{bergmann2022mvtec} provides an RGB image and an organized point cloud, in essence a 3-channel image in which each pixel holds an x-, y-, and z-coordinate, but no surface normals. For MVTec 3D-AD, we therefore compute surface normals directly from the organized point cloud grid, without explicit neighborhood searches or plane fitting. For each valid pixel, the tangent vectors $\mathbf{d}_U$ and $\mathbf{d}_V$ are computed as central differences between its immediate horizontal and vertical neighbors (one-sided differences at the borders), and the normal is obtained as their cross product, $\mathbf{n} = \mathbf{d}_V \times \mathbf{d}_U$. The orientation is chosen to point toward the camera, and the normals are normalized to unit length and transformed to 8-bit values. Pixels that do not contain coordinates, e.g., because of  occlusions, are assigned gray $(127,127,127)$.

\subsection{Multimodal Anomaly Synthesis}
\label{subsec:synthesis}
We adapt CutPaste to pairs of RGB and surface normal images. Depending on how the two modalities are interpreted, there are two straightforward ways to extend CutPaste to the multimodal case: either the two images are treated as one 6-channel image, in which case patches are cut and pasted at the same locations in both modalities, or they are treated as two independent images, in which case CutPaste is applied separately to the RGB image and the surface normal image. In reality, some defects are visible in both modalities, like sharp dents or scratches, while others, e.g., printing defects or shallow surface indentations, are only visible in one. We therefore implement both shared and separate CutPaste, setting the share of separate CutPaste to 0.5 by default.
Moreover, we do not constrain anomalies to foreground regions, since we found conventional geometry-based segmentation methods to be prone to errors at object borders (\Cref{fig:preprocessing}) and cumbersome to adapt to new objects and scenarios.

\subsection{Training and Inference Pipeline}
\label{subsec:training}
Our training pipeline uses the loss function defined in \Cref{eq:foundad_loss}. In contrast to FoundAD, it operates on concatenated features from both modalities. Given a defect-free training image tuple $(I_{\mathrm{RGB}}, I_\mathrm{N})$, either CutPaste generates an image tuple $(\hat{I}_{\mathrm{RGB}}, \hat{I}_\mathrm{N})$ containing synthetic anomalies as described above, or $(\hat{I}_{\mathrm{RGB}}, \hat{I}_\mathrm{N})$ is set to $(I_{\mathrm{RGB}}, I_\mathrm{N})$ if CutPaste is not applied. $I_{\mathrm{RGB}}$ and $\hat{I}_{\mathrm{RGB}}$ are fed into the RGB encoder $\theta_{\mathrm{RGB}}$, while $I_\mathrm{N}$ and $\hat{I}_\mathrm{N}$ are fed into the surface normal encoder $\theta_\mathrm{N}$. The resulting defect-free and abnormal features, taken from the 7th layer, $(f_{\mathrm{RGB}}, f_\mathrm{N})$ and $(\hat{f}_{\mathrm{RGB}}, \hat{f}_\mathrm{N})$ are concatenated in the channel dimension to $f$ and $\hat{f}$. Following the recipe in \Cref{subsec:preliminaries}, we apply dropout and, in contrast to FoundAD, patch-wise normalization to $\hat{f}$ before feeding it into the predictor, producing the corrected features $\hat{f}^*$, and train with the loss in \Cref{eq:foundad_loss}. The bottleneck in the predictor forces the features of both modalities to interact.
At inference, the embeddings of the RGB image $f_{\mathrm{RGB}} = \theta_{\mathrm{RGB}}(I_{\mathrm{RGB}})$ and of the normal image $f_\mathrm{N} = \theta_{\mathrm{N}}(I_\mathrm{N})$ are concatenated and, after patch-wise normalization, fed into the predictor. The anomaly scores  $s = \left\|f - f^*\right\|_2$ are calculated per patch as the difference between the corrected features $f^*=\phi(f)$ and the original features $f$ and upsampled bilinearly to match the input image resolution. Images are assigned the maximum pixel score.
\section{Experiments}
\subsection{Experimental Settings}
\textbf{Datasets.} We evaluate \method on MVTec 3D-AD \cite{bergmann2022mvtec} and Eyecandies \cite{10.1007/978-3-031-26348-4_27} adopting the evaluation protocol of CMDS-AD \cite{cmds-ad}, using the first 1, 2, or 4 images of each class as few-shot training datasets.
For multi-class training, we combine the class-wise few-shot samplings into one shared training dataset for MVTec 3D-AD and a separate shared training dataset for Eyecandies, adapting the dataset creation policy of FoundAD \cite{ICLR2026_FoundAD} and IIPAD \cite{ICLR2025_IIPAD} to a multimodal setting. Eyecandies provides, for each sample, a grayscale depth map, a color encoded surface normal image, and six RGB images taken from the same pose but with different lighting conditions. We only use the surface normal image and the RGB image with index 4 to match the settings of CMDS-AD. 

\textbf{Evaluation Metrics.} We employ standard evaluation metrics to assess classification and segmentation performance: (1) area under the Receiver Operating Characteristic on image (ROC\textsuperscript{I}) and pixel (ROC\textsuperscript{P}) scores, assessing the model's general capability to separate between normal and anomalous samples; (2) Per-Region Overlap at 30\% (PRO-30\%) and, stricter regarding the contrast of anomaly maps, 1\% (PRO-1\%) false positive rate, which provide a measure of anomaly localization quality unbiased by the anomalies' spatial extent. 

\textbf{Implementation.}
\label{sec:implemetation}
We evaluate our method in a single-class and a multi-class setting. In both settings, we use the same set of hyperparameters as described in \Cref{sec:methodology}. For training, we use a standard Adam optimizer \cite{kingma2015adam} as implemented in PyTorch \cite{paszke2017automatic} with an initial learning rate of 0.001 and cosine annealing with a minimum learning rate of 0.0001 with a batch size of 8 and train for 1000 epochs, adapting FoundAD's \cite{ICLR2026_FoundAD} empirically determined training setup.  Following \cite{Wang_2023_CVPR,Costanzino_2024_CVPR,cmds-ad}, we resize all images to $224 \times 224$ pixels for both training and testing. All experiments are run on one NVIDIA A100 graphics card. 

\textbf{Baselines.}
In the single-class setting, we compare \method with the state-of-the-art few-shot multimodal anomaly detection method CMDS-AD \cite{cmds-ad} on MVTec 3D-AD and Eyecandies. We include their published results and our reproductions of their pipeline where we deactivated plane removal and mask generation by RANSAC and class-specific smoothing of anomaly maps (after once reproducing the originally published results).

Their repository \cite{cai2026cmdsad_code} shows that restricting the augmentation training to few-shot data does not lower performance, so published results are comparable to our preprocessing-free reproduction.

In the multi-class setting, we compare \method to Dinomaly2 \cite{guo2026dinomaly2unifiedframeworkunsupervised} and UniMF \cite{UniMF}, the two only multi-class and few-shot multimodal anomaly detection methods. We reevaluate Dinomaly2 on MVTec 3D-AD, since it does not report 1-, and 2-shot results and evaluate it on Eyecandies due to the lack of any published results. On both datasets, we evaluate once using our grid-based surface normals and once using their entire preprocessing pipeline, including background plane removal, morphological closing, and conversion to color-encoded depth images. On Eyecandies, we either use the raw normal images, or color encode the depth images, without further preprocessing. For comparability with \method and CMDS-AD, we use DINO-ViT-B \cite{Caron_2021_ICCV} with a patch size of 8, instead of the default backbone DINOv2 \cite{oquab2024dinov2}. For UniMF, we report the published results, which are not entirely comparable on Eyecandies, since obtained by out-of-domain training on MVTec 3D-AD.

\subsection{Quantitative Results}
\Cref{tab:vs_cmds} compares \method against the single-class few-shot multimodal baseline CMDS-AD \cite{cmds-ad} and the multi-class few-shot multimodal baselines Dinomaly2 \cite{guo2026dinomaly2unifiedframeworkunsupervised} and UniMF\cite{UniMF}. 

In the multi-class setting, \method outperforms UniMF and our reproduction of Dinomaly2 in both classification and segmentation on both MVTec 3D-AD and Eyecandies in nearly all settings. 
In the single-class setting, \method performs competitively to CMDS-AD. Notably, it achieves always the best PRO-1\% scores. Regarding classification, \method obtains competitive results on MVTec 3D-AD, but is outperformed by preprocessing-free CMDS-AD on Eyecandies. The background in Eyecandies contains significantly more 3D structure. Thus, we suspect that the few-shot single-class setting does not provide a sufficient amount of training data to reliably learn the cross-modal feature relationship. Both the multi-class setting and CMDS-AD's data augmentation pipeline extend this insufficient amount of training data. 

Comparing the results with and without preprocessing,  there is a clear conclusion in the multi-class setting, where Dinomaly2 without preprocessing (and  UniMF and \method as well) consistently perform better than Dinomaly2 with preprocessing. In the single-class setting, there are mixed effects. On Eyecandies, CDMS-AD's ROC\textsuperscript{I} is consistently improved by omitting preprocessing, while on MVTec 3D-AD, this is only the case in the 1-shot setting, and the localization performance generally decreases.

\begin{table*}[t]
\centering
\caption{Comparison of anomaly detection and localization performance on MVTec 3D-AD and Eyecandies with CMDS-AD \cite{cmds-ad} in single-class setting and UniMF\cite{UniMF} and Dinomaly2 \cite{guo2026dinomaly2unifiedframeworkunsupervised} in multi-class setting using 1, 2 or 4 training shots. \textbf{Bold} indicates the best performance. MC indicates multi-class training. \underline{Underline} indicates runner-up. PP indicates whether heuristic pre- and postprocessing was applied. $^{\dagger}$ Results taken from respective publication. $^{\ddagger}$ Our reproduction of the pipeline. $^*$ Results reported by \cite{UniMF} following out-of-domain training.}
\label{tab:vs_cmds}
\renewcommand{\arraystretch}{1.15}
\small
\begin{tabular}{clcccccccccc}
\toprule
\multirow{2}{*}{$k$-Shot} & \multirow{2}{*}{Method} & \multirow{2}{*}{MC} & \multirow{2}{*}{PP}
    & \multicolumn{4}{c}{MVTec 3D-AD}
    & \multicolumn{4}{c}{Eyecandies} \\
\cmidrule(lr){5-8}\cmidrule(lr){9-12}
    & & & & \textbf{ROC\textsuperscript{I}} & \textbf{ROC\textsuperscript{P}} & \textbf{PRO-30\%} & \textbf{PRO-1\%}
    & \textbf{ROC\textsuperscript{I}} & \textbf{ROC\textsuperscript{P}} & \textbf{PRO-30\%} & \textbf{PRO-1\%} \\
\midrule
\multirow{7}{*}{\textbf{1}}
    &CMDS-AD \cite{cmds-ad}$^{\dagger}$ & \xmark & \cmark &\underline{79.6}&\textbf{98.3}&\textbf{94.2}&\underline{36.0}&77.2&--&\textbf{85.5}&--\\
    & CMDS-AD \cite{cmds-ad}$^{\ddagger}$ & \xmark & \xmark & \textbf{81.2}&97.8&92.3&31.8&\textbf{83.4}&\textbf{96.4}&\underline{84.8}&\underline{28.3}\\
    & \method & \xmark & \xmark & \underline{79.6} & \underline{98.2} & \underline{93.9} & \textbf{50.0} & 74.8 & \underline{94.8} & 82.6 & \textbf{44.5} \\
    \cmidrule(lr){2-12}
    &UniMF \cite{UniMF}$^\dagger$ & \cmark &\xmark & \underline{76.9} & 97.2 & 90.4 &--&\underline{75.5$^*$}&\underline{95.7$^*$}&82.7$^*$&--\\
    & Dinomaly2 \cite{guo2026dinomaly2unifiedframeworkunsupervised}$^{\ddagger}$ & \cmark & \cmark & 67.9&96.8&89.3&33.5& 69.4& 93.8& 80.7&25.7\\
    & Dinomaly2 \cite{guo2026dinomaly2unifiedframeworkunsupervised}$^{\ddagger}$ & \cmark & \xmark & 71.7& \underline{97.4}&\underline{91.1}&\underline{39.3}&72.9&\underline{95.7}&\underline{85.5}&\underline{37.6}\\
    & \method & \cmark & \xmark & \textbf{77.4} & \textbf{98.1} & \textbf{93.5} & \textbf{49.7} & \textbf{83.6} & \textbf{96.8} & \textbf{88.2} & \textbf{48.0} \\
\midrule
\multirow{7}{*}{\textbf{2}}
    & CMDS-AD \cite{cmds-ad}$^{\dagger}$ & \xmark & \cmark &\underline{83.0}& \textbf{98.5} &\textbf{94.8}&\underline{37.5}& 80.2& --& \underline{85.8}&--\\
    & CMDS-AD \cite{cmds-ad}$^{\ddagger}$ & \xmark & \xmark & 81.9&97.9&92.7&32.9& \textbf{86.3}&\textbf{96.7}&85.7&\underline{30.9}\\
    & \method & \xmark & \xmark & \textbf{83.8} & \underline{98.2} & \underline{94.1} & \textbf{55.2} & \underline{81.7} & \underline{95.7} & \textbf{86.8} & \textbf{49.4} \\
    \cmidrule(lr){2-12}
    & UniMF \cite{UniMF}$^\dagger$& \cmark &\xmark & \textbf{78.2} &97.5 &90.9 & -- & \underline{78.4}$^*$&\underline{95.9$^*$}&83.3$^*$&-- \\
    & Dinomaly2 \cite{guo2026dinomaly2unifiedframeworkunsupervised}$^{\ddagger}$ & \cmark & \cmark & 72.1&97.0&90.2&39.6& 73.7&94.4&82.4&30.2\\
    & Dinomaly2 \cite{guo2026dinomaly2unifiedframeworkunsupervised}$^{\ddagger}$ & \cmark & \xmark & 74.1& \underline{97.7} & \textbf{92.5} & \underline{42.9}&77.0&\underline{95.9} &\underline{86.6}&\underline{42.6} \\
    & \method & \cmark & \xmark & \underline{78.0} & \textbf{97.8} & \textbf{92.5} & \textbf{49.5} & \textbf{81.9} & \textbf{96.9} & \textbf{88.6} & \textbf{51.1} \\
\midrule
\multirow{7}{*}{\textbf{4}}
    & CMDS-AD \cite{cmds-ad}$^{\dagger}$ & \xmark & \cmark &\textbf{87.1}&\textbf{98.9} &\underline{95.8}&\underline{41.0}&82.7&--&\underline{87.7}&--\\
    & CMDS-AD \cite{cmds-ad}$^{\ddagger}$ & \xmark & \xmark & 85.0&98.1&93.2&35.0&\textbf{87.4}&\underline{96.9}&86.2&31.9\\
    & \method & \xmark & \xmark & \underline{86.2} & \underline{98.8} & \textbf{96.0} & \textbf{61.5} & \underline{84.8} & \textbf{97.5} & \textbf{90.6} & \textbf{56.5} \\
    \cmidrule(lr){2-12}
    &UniMF \cite{UniMF}$^\dagger$ &\cmark & \xmark & 79.4 & 97.8 & 92.0& --& 79.0$^*$&95.9$^*$&83.7$^*$&--\\
    & Dinomaly2 \cite{guo2026dinomaly2unifiedframeworkunsupervised}$^{\ddagger}$ & \cmark & \cmark & 78.3&97.7&92.0&48.7&76.8&95.6&86.2&40.3 \\
    & Dinomaly2 \cite{guo2026dinomaly2unifiedframeworkunsupervised}$^{\ddagger}$ & \cmark & \xmark &\underline{82.1}&\underline{98.4}&\underline{94.8}&\underline{53.7}&\underline{80.5} &\underline{96.9} &\underline{89.3} &\underline{49.9} \\
    & \method & \cmark & \xmark & \textbf{87.4} & \textbf{99.0} & \textbf{96.3} & \textbf{60.5} & \textbf{87.4} & \textbf{97.6} & \textbf{91.1} & \textbf{58.8} \\
\bottomrule
\end{tabular}
\end{table*}
\subsection{Inference Time and Memory}
\Cref{tab:time_and_mem} shows the average inference time for data preparation $T_{\mathrm{P}}$, including preprocessing and surface normal computation, and anomaly detection $T_{\mathrm{AD}}$,  and the maximum memory occupation on the test set of MVTec 3D-AD. Regarding preprocessing, \method is clearly the fastest, while CMDS-AD \cite{cmds-ad} and Dinomaly2 \cite{guo2026dinomaly2unifiedframeworkunsupervised} both take several seconds, which correlates with their increased amount of additional preprocessing. $T_{\mathrm{AD}}$ of Dinomaly2 and \method is on par at 32 and 34\,ms, respectively, while CMDS-AD takes 12.5\,s. This stems from the additional generation of synthetic surface normals and their subsequent denoising.
We count this as part of the inference since, unlike plane removal, it can be neither substituted by a different sensor nor omitted, and must be applied to every unseen sample. 
It also increases peak GPU memory usage to 27.8 GB, compared with 585 MB for \method and 730 MB for Dinomaly2. 
\begin{table}[htbp]
    \centering
    \caption{Inference time for data preparation $T_{\mathrm{P}}$, anomaly detection $T_{\mathrm{AD}}$ and maximum GPU memory on MVTec 3D-AD \cite{bergmann2022mvtec} with NVIDIA A100, averaged over all 1197 test images.}
    \label{tab:time_and_mem}
    \begin{tabular}{lcccc}
        \toprule
        Method & $T_{\mathrm{P}}$ (ms) & $T_{\mathrm{AD}}$ (ms)& Mem (MB)\\
        \midrule
        \method&106.4 & 34.4 &585.2\\ 
        CMDS-AD \cite{cmds-ad}&3489.8&12509.0&27835.0\\
        Dinomaly2 \cite{guo2026dinomaly2unifiedframeworkunsupervised}&15211.7&32.0&730.4\\
        \bottomrule
        
    \end{tabular}
\end{table}

\subsection{Per-Class and Qualitative Results}
\label{sec:classwise}
\begin{figure}
    \centering
    \includegraphics[width=\linewidth]{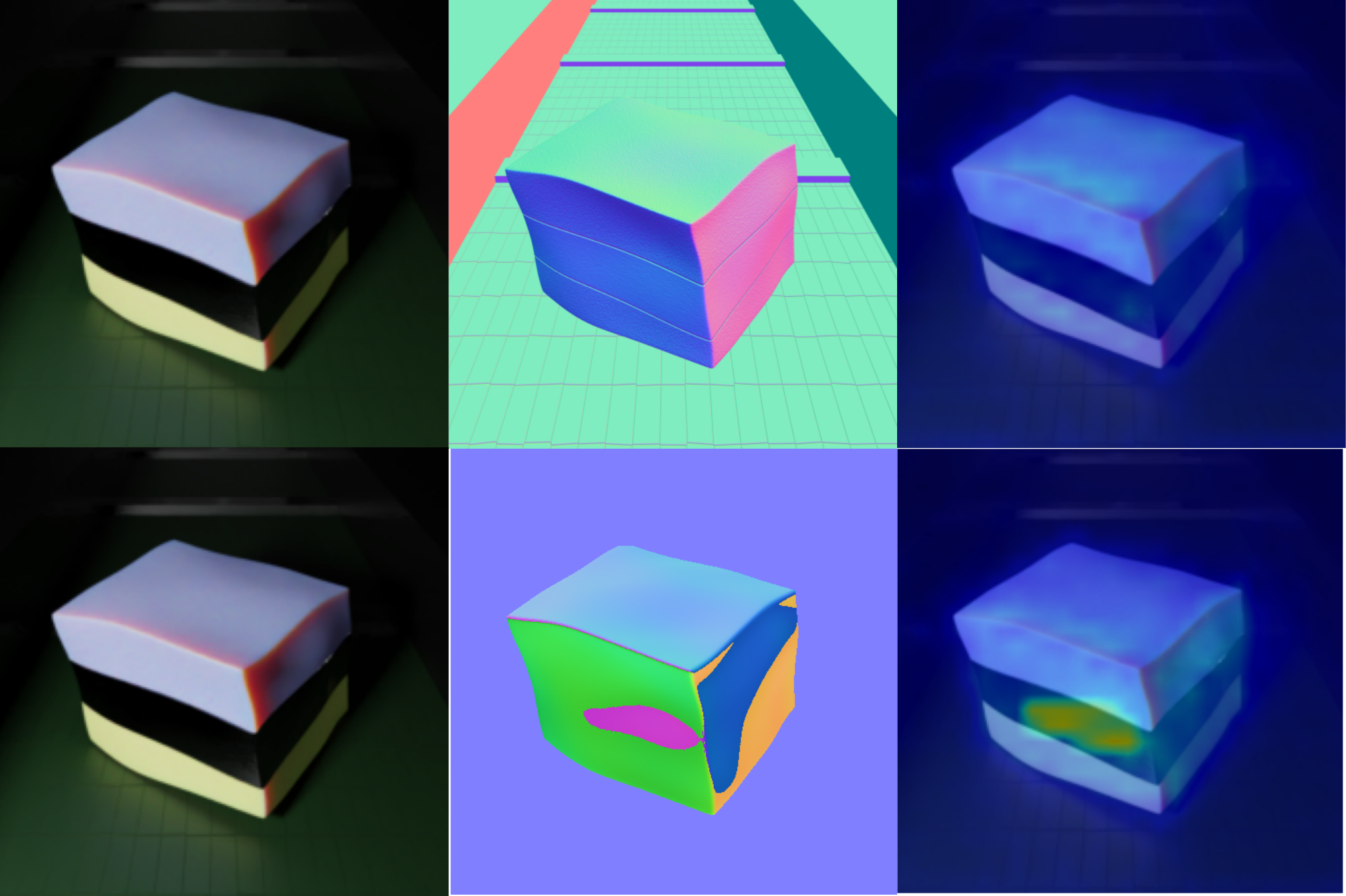}
    \caption{Artifacts in CMDS-AD's \cite{cmds-ad} preprocessing for Eyecandies. Columns show from left to right RGB image, normal image, and anomaly map. Top row is with raw data, bottom row is with preprocessed data. RGB image is identical for both. Anomaly map of preprocessed data shows false positive detection by \method induced by artifacts from  preprocessing.}
    \label{fig:LicoriceSandwich}
\end{figure}

\begin{figure}
    \centering
    \includegraphics[width=\linewidth]{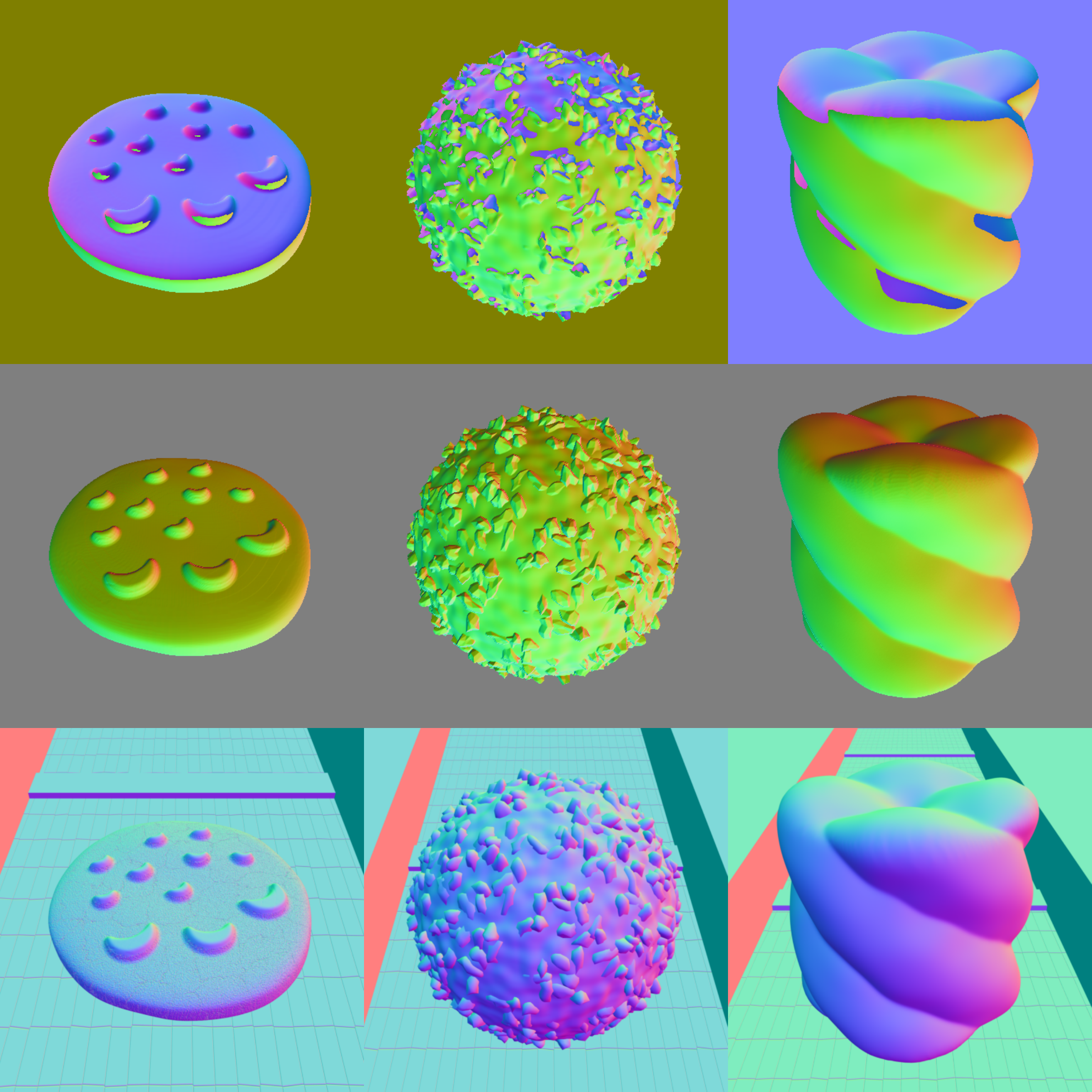}
    \caption{Difference in how normals are computed. Top row: Background removal and normals from CMDS-AD. Middle row: Background removal according to CMDS-AD, normals from grid differences (\method). Bottom row: Eyecandies normals images. }
    \label{fig:normals}
\end{figure}

As shown in \Cref{fig:preprocessing}, the standard preprocessing pipeline applied to MVTec 3D-AD \cite{bergmann2022mvtec} can remove more data than actually intended. Additionally, computing normals from plane fitting \cite{Li_2025_ICCV_FIND,cmds-ad} affects the  results. In the following, we show the effects on performance of \method on MVTec 3D-AD \cite{bergmann2022mvtec} in \Cref{tab:delta_mvtec3d} and Eyecandies \cite{10.1007/978-3-031-26348-4_27} in \Cref{tab:delta_eyecandies}. For MVTec 3D-AD, there are mixed effects of preprocessing. Negative effects on classification are most pronounced for the class \textit{dowel} already shown  in \Cref{fig:preprocessing}, for which preprocessing degrades ROC\textsuperscript{I} from 74.0\% to 51.8\%, hardly better than a random classifier, while \textit{bagel} shows the largest improvement. Regarding segmentation, \textit{rope} and \textit{foam} show the most pronounced performance drops, while again \textit{bagel} shows the largest improvement. Mean performance, both in classification and segmentation, is also negatively influenced by preprocessing. To decouple the effects of plane removal and normal computation, we include the same experiment, but with grid-based normals, in the supplement. It shows the same drop in classification performance for \textit{dowel}, but segmentation is generally less affected.
On Eyecandies, the negative effects of preprocessing are stronger. A reason for this is that the normals delivered by Eyecandies are free from artifacts, so the preprocessing introduces a bigger delta: the depth images also delivered by Eyecandies are temporarily converted into an organized point cloud. From that point cloud, normals are regenerated using plane fitting. While working stably on MVTec 3D-AD, this induces occasional artifacts on Eyecandies, as clearly visible in \Cref{fig:LicoriceSandwich}. If the model did not see such artifacts in its training data, it interprets them as anomalies. Calculating normals directly from the grid, analogously to our normal computation on MVTec 3D-AD, seems to be more robust in this scenario, as visible in \Cref{fig:normals}. 

\begin{table}[t]
\centering
\caption{\method on MVTec 3D-AD in the 4-shot multi-class setting: Per-class delta of ROC\textsuperscript{I} and PRO-1\%, preprocessed vs.\ raw. Positive effects of preprocessing in Blue. Negative effects of preprocessing in Red.}
\label{tab:delta_mvtec3d}
\begin{tabular}{lcccc}
\toprule
\multirow{2}{*}{Class} & \multicolumn{2}{c}{ROC\textsuperscript{I}} & \multicolumn{2}{c}{PRO-1\%} \\
\cmidrule(lr){2-3}\cmidrule(lr){4-5}
& Raw & $\Delta$ & Raw & $\Delta$ \\
\midrule
              dowel  & 74.0  & \cellcolor[rgb]{0.905 0.298 0.235} $-22.2$  & 36.6  & \cellcolor[rgb]{0.996 0.973 0.970} $-0.8$ \\
               rope  & 97.1  & \cellcolor[rgb]{0.956 0.676 0.647} $-9.2$  & 65.7  & \cellcolor[rgb]{0.905 0.299 0.236} $-20.0$ \\
             potato  & 98.2  & \cellcolor[rgb]{0.980 0.854 0.841} $-4.2$  & 85.5  & \cellcolor[rgb]{0.991 0.930 0.924} $-2.0$ \\
              peach  & 87.9  & \cellcolor[rgb]{0.984 0.882 0.871} $-3.4$  & 65.8  & \cellcolor[rgb]{0.994 0.952 0.948} $-1.4$ \\
        cable gland  & 79.5  & \cellcolor[rgb]{0.999 0.994 0.994} $-0.2$  & 35.9  & \cellcolor[rgb]{0.904 0.928 0.965} $+2.4$ \\
             carrot  & 94.7  & \cellcolor[rgb]{0.976 0.982 0.991} $+0.6$  & 85.2  & \cellcolor[rgb]{1.000 0.997 0.997} $-0.1$ \\
               tire  & 68.9  & \cellcolor[rgb]{0.961 0.971 0.986} $+1.0$  & 48.8  & \cellcolor[rgb]{0.984 0.884 0.873} $-3.3$ \\
             cookie  & 92.3  & \cellcolor[rgb]{0.959 0.970 0.985} $+1.0$  & 59.6  & \cellcolor[rgb]{0.900 0.926 0.964} $+2.5$ \\
               foam  & 89.4  & \cellcolor[rgb]{0.922 0.942 0.972} $+1.9$  & 62.5  & \cellcolor[rgb]{0.932 0.498 0.453} $-14.3$ \\
              bagel  & 92.3  & \cellcolor[rgb]{0.850 0.888 0.945} $+3.7$  & 59.5  & \cellcolor[rgb]{0.796 0.848 0.926} $+5.1$ \\
\midrule
      \textbf{Mean}  & 87.4  & \cellcolor[rgb]{0.985 0.892 0.882} $-3.1$  & 60.5  & \cellcolor[rgb]{0.985 0.888 0.878} $-3.2$ \\
\bottomrule
\end{tabular}
\end{table}

\begin{table}[t]
\centering
\caption{\method on Eyecandies in the 4-shot multi-class setting: Per-class delta of ROC\textsuperscript{I} and PRO-1\%, preprocessed vs.\ raw. Positive effects of preprocessing in Blue. Negative effects of preprocessing in Red.}
\label{tab:delta_eyecandies}
\begin{tabular}{lcccc}
\toprule
\multirow{2}{*}{Class} & \multicolumn{2}{c}{ROC\textsuperscript{I}} & \multicolumn{2}{c}{PRO-1\%} \\
\cmidrule(lr){2-3}\cmidrule(lr){4-5}
& Raw & $\Delta$ & Raw & $\Delta$ \\
\midrule
   LicoriceSandwich  & 96.6  & \cellcolor[rgb]{0.923 0.433 0.382} $-16.2$  & 64.5  & \cellcolor[rgb]{0.905 0.298 0.235} $-22.8$ \\
    HazelnutTruffle  & 72.5  & \cellcolor[rgb]{0.939 0.551 0.510} $-12.8$  & 25.8  & \cellcolor[rgb]{0.975 0.819 0.802} $-5.2$ \\
          GummyBear  & 90.2  & \cellcolor[rgb]{0.945 0.595 0.559} $-11.5$  & 66.9  & \cellcolor[rgb]{0.937 0.537 0.496} $-13.2$ \\
           Lollipop  & 76.7  & \cellcolor[rgb]{0.951 0.639 0.606} $-10.3$  & 34.8  & \cellcolor[rgb]{0.955 0.668 0.638} $-9.5$ \\
          CandyCane  & 61.6  & \cellcolor[rgb]{0.954 0.657 0.627} $-9.8$  & 31.0  & \cellcolor[rgb]{0.945 0.597 0.561} $-11.5$ \\
        Marshmallow  & 100.0  & \cellcolor[rgb]{0.974 0.809 0.792} $-5.4$  & 79.5  & \cellcolor[rgb]{0.979 0.842 0.828} $-4.5$ \\
   ChocolatePraline  & 96.6  & \cellcolor[rgb]{0.976 0.826 0.810} $-5.0$  & 61.2  & \cellcolor[rgb]{0.932 0.500 0.455} $-14.3$ \\
    ChocolateCookie  & 82.6  & \cellcolor[rgb]{0.989 0.921 0.914} $-2.2$  & 63.3  & \cellcolor[rgb]{0.938 0.539 0.498} $-13.1$ \\
    PeppermintCandy  & 100.0  & \cellcolor[rgb]{0.997 0.978 0.976} $-0.6$  & 79.3  & \cellcolor[rgb]{0.955 0.666 0.637} $-9.5$ \\
           Confetto  & 97.6  & \cellcolor[rgb]{1.000 1.000 1.000} $0.0$  & 81.2  & \cellcolor[rgb]{0.936 0.530 0.488} $-13.4$ \\
\midrule
      \textbf{Mean}  & 87.4  & \cellcolor[rgb]{0.965 0.741 0.718} $-7.4$  & 58.8  & \cellcolor[rgb]{0.945 0.590 0.553} $-11.7$ \\
\bottomrule
\end{tabular}
\end{table}


\subsection{Ablation Studies}
\label{sec:ablation_studies}
\begin{figure}
    \centering
    \includegraphics[width=\linewidth]{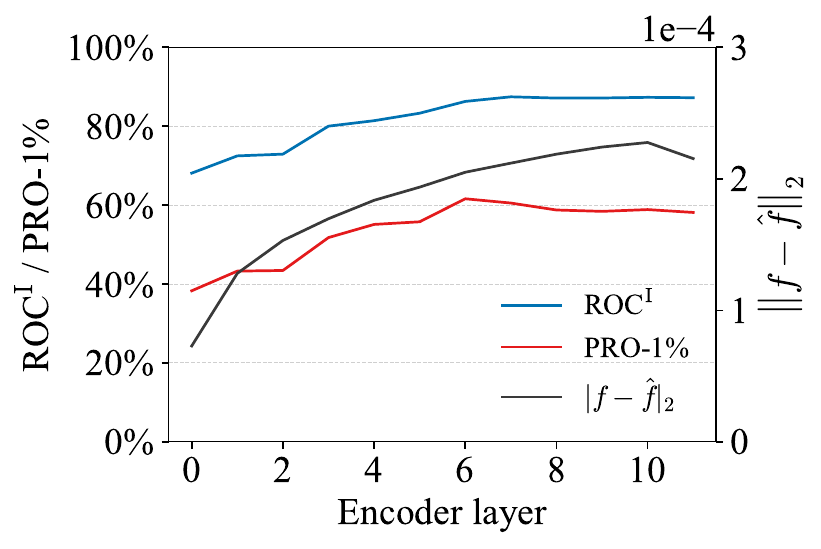}
    \caption{Variation of the encoder layer on MVTec 3D-AD 4-shot in the multi-class setting, evaluated by ROC\textsuperscript{I} and PRO-1\%. Left y-axis: Anomaly detection metrics. Right y-axis: $L_2$ feature distance produced in the specific layer by application of our multimodal CutPaste.}
    \label{fig:ablation_encoder_layer}
\end{figure}

In the ablation studies, we evaluate the sensitivity of \method to the chosen encoder layer, the CutPaste synthesis probability, the probability of modality-separated CutPaste, the dropout probability, the number of layers in the predictor and the channel dimension of the predictor bottleneck. \Cref{fig:ablation_encoder_layer} shows that the encoder layer, from which the features are taken, has a strong impact. The study suggests that deeper layers of DINO provide more anomaly information than shallow layers: both ROC\textsuperscript{I} and PRO-1\% increase from layer 0 to 6 and subsequently saturate. For comparison, we include the difference in features produced by applying CutPaste, which exhibits a similar pattern, although it peaks at layer 10 instead of layer 6. However, it may serve as a proxy for selecting the layer in the absence of labeled validation data for hyperparameter search, since it would prevent a user from selecting an excessively shallow layer. We also test the influence of the other hyperparameters mentioned. However, apart from a slight increase in performance with increasing dropout probability, the performance of \method is quite stable with respect to these other parameters. Thus, the remaining plots are presented in the supplement.

Furthermore, we investigate the influence of input data and the interplay of multimodal data. To this end, we train \method unimodally on either the RGB or the surface normal image, and additionally investigate whether the surface normals acquired by a physical sensor can be substituted with those generated by the foundational normal estimator of Marigold v2 \cite{pavlovic2026marigoldv2}. \Cref{tab:abl_modality} shows the results, indicating substantial performance degradation from unimodal training and, in particular, from substituting actual 3D sensor data with surface normals generated by Marigold v2. Additionally, we evaluate the potential of late fusion by fusing the anomaly maps from per-modality training by element-wise summation ($+$), multiplication ($\times$), and maximum (max). While summation and multiplication substantially improve the single-modality results, maximum fusion does not improve them. Nevertheless, the shared predictor of \method still outperforms the late fusion approaches, which justifies this design choice. 

\begin{table}
    \centering
    \caption{Importance of multimodal input data and feature-level fusion. Ablation of input modalities for \method in
    multi-class 4-shot setting on MVTec 3D-AD \cite{bergmann2022mvtec}. $N$ denotes normals derived from raw dataset point cloud
    data, $N_s$ denotes normals generated by Marigold v2 \cite{pavlovic2026marigoldv2}. For Fusion, \textit{Feature} denotes \method's shared predictor, $+$ denotes element-wise summation, $\times$ element-wise multiplication, and max element-wise maximum.}
    \label{tab:abl_modality}
    \resizebox{\linewidth}{!}{
    \begin{tabular}{ccclccc}
        \toprule
        RGB & $N$ & $N_\mathrm{s}$  &Fusion& \textbf{ROC\textsuperscript{I}} & \textbf{PRO-30\%} & \textbf{PRO-1\%}\\
        \midrule
        \cmark&\xmark&\xmark &None&72.3&90.6&40.1\\
        \xmark&\cmark&\xmark &None&75.8&89.6&43.3\\        
        \cmark&\cmark&\xmark &$+$&80.7&95.5&52.4\\
        \cmark&\cmark&\xmark &$\times$&83.2&95.4&52.9\\
        \cmark&\cmark&\xmark &max&73.7&93.4&41.7\\
        \cmark&\xmark&\cmark &Feature&76.6&88.6&37.6\\
        \cmark&\cmark&\xmark &Feature&\textbf{87.4}&\textbf{96.3}&\textbf{60.5}\\
        \bottomrule
    \end{tabular}
    }
\end{table}

\section{Conclusion}
We presented \method, a few-shot, multi-class, multimodal anomaly detection method that operates without dataset-specific heuristic pre- and post-processing: apart from computing surface normals from the organized point cloud, it uses no plane removal, foreground masking, generative augmentation, or per-class postprocessing, and a single set of hyperparameters throughout. Despite this simplicity, \method achieves the best PRO-1\% localization in every few-shot setting on MVTec 3D-AD and Eyecandies, with comparable ROC\textsuperscript{I}, and it is applicable to single-class and multi-class tasks. Our analysis shows that the heuristics common in this field are not harmless: re-running CMDS-AD without heuristics reduces its localization performance, but increases detection performance on Eyecandies, and for \method, preprocessing dramatically lowers performance on average on both benchmarks.
We further find that normals predicted by Marigold v2 cannot replace sensed ones, and that the CutPaste feature distance serves as a label-free proxy for selecting the encoder layer. 
Our evaluation also points to open questions. The superior PRO-1\% performance does not yet propagate to superior ROC\textsuperscript{I} performance; closing this gap without reintroducing heuristics is a natural next step. Likewise, our evaluation covers two benchmarks, one of them synthetic, and should be extended to multi-view, more industry-relevant benchmarks such as Real-IAD MVN \cite{RealIADMVN}, and to further modality combinations. Taken together, however, our results suggest that much of the engineering accumulated in multimodal anomaly detection can be accomplished by the actual methods themselves -- a precondition for inspection systems that must adapt to new products without per-product tuning.
\section*{LLM Usage Statement}
For this paper, ChatGPT, Claude, and locally hosted DeepSeek-V4-Flash and GLM-5.3-Flash were used to review and correct text, plots, and formatting. Locally hosted DeepSeek-V4-Flash using the Github Copilot harness was employed for coding. Research for related work was assisted by Undermind.

{
    \small
    \bibliographystyle{ieeenat_fullname}
    \bibliography{main}
}

\clearpage
\setcounter{page}{1}
\maketitlesupplementary
\setcounter{section}{0}
\renewcommand{\thesection}{\Alph{section}}
\section{Stepwise Ablation of Preprocessing of \method and CMDS-AD}
\begin{figure*}
    \centering
    \includegraphics[width=\textwidth]{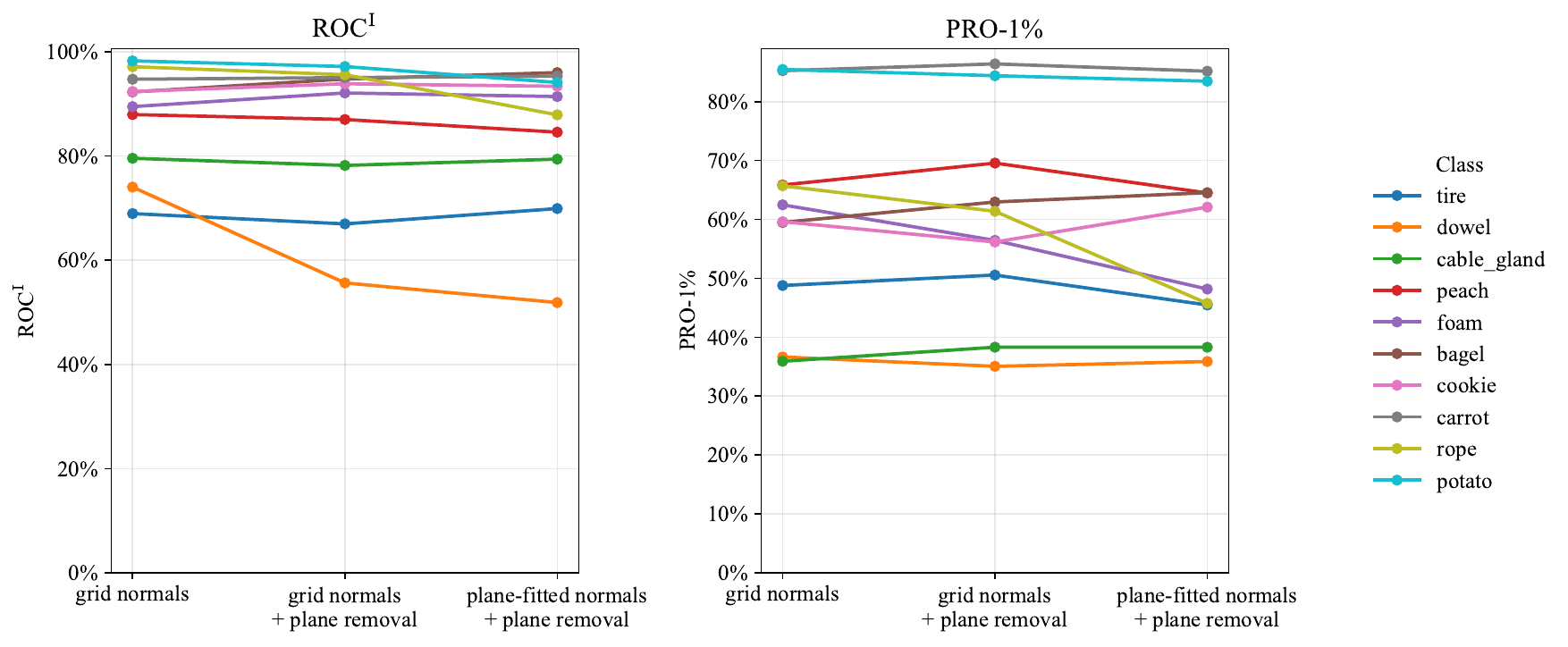}
    \caption{\method on MVTec 3D-AD in 4-shot multi-class setting, with different stages of preprocessing. Grid-based normals is the default of \method, plane-fitting normals + background removal is the default of CMDS-AD \cite{cmds-ad}.}
    \label{fig:abl_prepro_difemmad}
\end{figure*}

\begin{figure*}
    \centering
    \includegraphics[width=\textwidth]{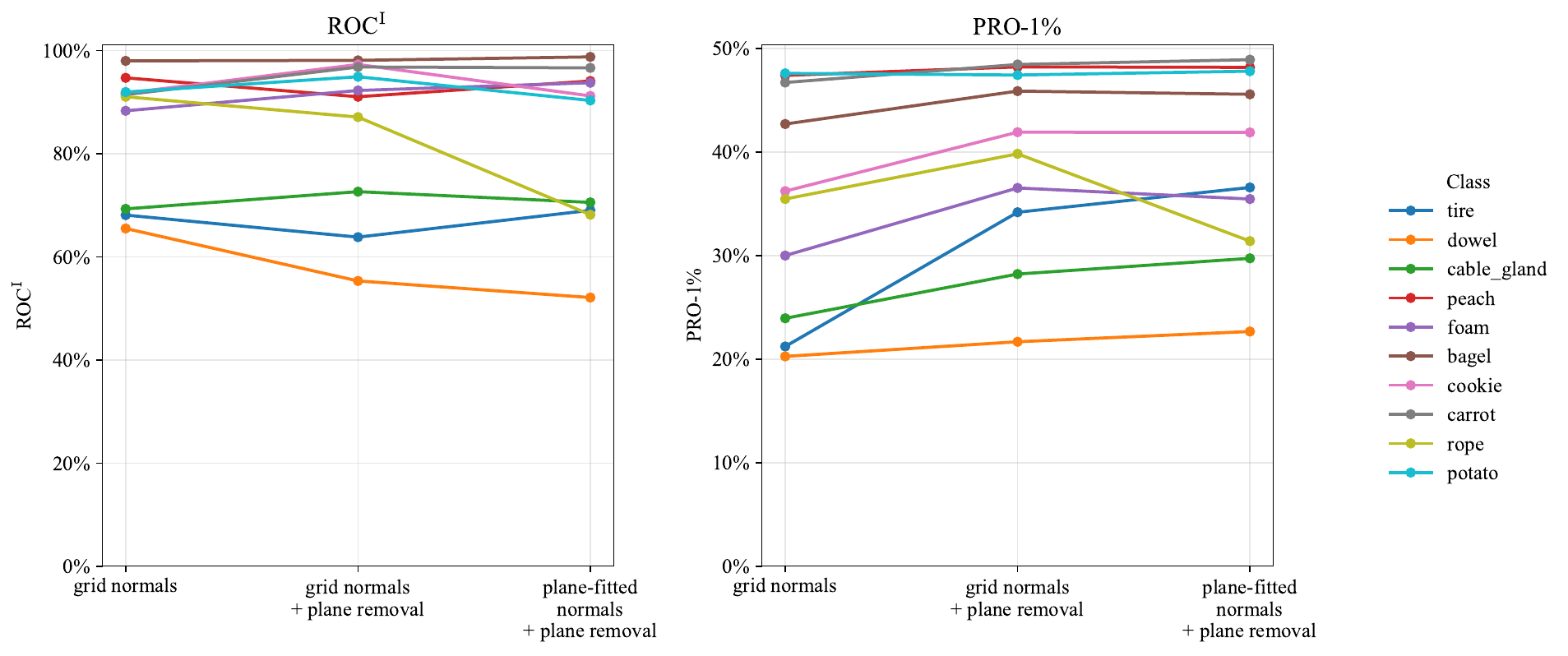}
    \caption{CMDS-AD \cite{cmds-ad} on MVTec 3D-AD in 4-shot single-class setting, with different stages of preprocessing.  Grid-based normals is the default of \method, plane-fitting normals + background removal is default of CMDS-AD \cite{cmds-ad}.}
    \label{fig:abl_prepro_cmdsad}
\end{figure*}

The main paper reports the combined effect of two preprocessing choices: how normals are computed from the point cloud, and whether the background plane is removed. Here, we separate both effects by evaluating \method and CMDS-AD~\cite{cmds-ad} on MVTec 3D-AD~\cite{bergmann2022mvtec} with three inputs: (1) \method's grid-based normals (\cref{subsec:normals}) without plane removal; (2) grid-based normals with RANSAC~\cite{ransac} plane removal (threshold 5\,mm); and (3) plane removal with CMDS-AD's normals, obtained by plane fitting over at most 30 points within a 1\,cm radius. Note that \method is evaluated in the 4-shot multi-class and CMDS-AD in the 4-shot single-class setting. Moreover, note that (3) is still not the full reproduction of CMDS-AD, which would additionally include the use of binary masks obtained from the preprocessing for their mask-aware focusing loss and the category-dependent smoothing of the anomaly maps.
\Cref{tab:abl_prepro_difemmad} and \Cref{fig:abl_prepro_difemmad} show the results for \method, while \Cref{tab:abl_prepro_cmdsad} and \Cref{fig:abl_prepro_cmdsad} show the results for CMDS-AD. With more extensive preprocessing, ROC\textsuperscript{I} decreases slightly for both methods. PRO-1\%, however, behaves differently: it also decreases for \method, whereas CMDS-AD benefits, particularly from background removal. Nevertheless, some categories share common trends within both methods. As expected, \textit{dowel} suffers from background plane removal, whereas \textit{rope} suffers mainly from the plane-fitted normals.
\begin{table}[h]
\centering
\caption{\method on MVTec 3D-AD, 4-shot multi-class setting: ROC\textsuperscript{I} and PRO-1\% for the three different preprocessing setups, values in \%. Grid-based normals are the default of \method, plane-fitting normals + background removal is the default of CMDS-AD \cite{cmds-ad}.}
\label{tab:abl_prepro_difemmad}
\resizebox{\linewidth}{!}{
\begin{tabular}{lcccccc}
\toprule
\multirow{2}{*}{Class} & \multicolumn{2}{c}{\shortstack{grid normals}} & \multicolumn{2}{c}{\shortstack{grid normals \\ + plane removal}} & \multicolumn{2}{c}{\shortstack{plane-fitted normals \\ + plane removal}} \\
\cmidrule(lr){2-3}\cmidrule(lr){4-5}\cmidrule(lr){6-7}
& ROC\textsuperscript{I} & PRO-1\% & ROC\textsuperscript{I} & PRO-1\% & ROC\textsuperscript{I} & PRO-1\% \\
\midrule
              tire & 68.9 & 48.8 & 66.9 & 50.6 & 69.9 & 45.5 \\
             dowel & 74.0 & 36.6 & 55.6 & 35.1 & 51.8 & 35.9 \\
       cable gland & 79.5 & 35.9 & 78.2 & 38.3 & 79.4 & 38.3 \\
             peach & 87.9 & 65.8 & 87.0 & 69.6 & 84.5 & 64.5 \\
              foam & 89.4 & 62.5 & 92.1 & 56.4 & 91.4 & 48.2 \\
             bagel & 92.3 & 59.5 & 94.7 & 63.0 & 96.0 & 64.5 \\
            cookie & 92.3 & 59.6 & 93.8 & 56.2 & 93.3 & 62.1 \\
            carrot & 94.7 & 85.2 & 95.0 & 86.4 & 95.3 & 85.2 \\
              rope & 97.1 & 65.7 & 95.6 & 61.4 & 87.9 & 45.7 \\
            potato & 98.2 & 85.5 & 97.1 & 84.4 & 94.1 & 83.5 \\
\midrule
      \textbf{Mean} & 87.4 & 60.5 & 85.6 & 60.1 & 84.4 & 57.3 \\
\bottomrule
\end{tabular}
}
\end{table}

\begin{table}[h]
\centering
\caption{CMDS-AD \cite{cmds-ad} on MVTec 3D-AD, 4-shot single-class setting: ROC\textsuperscript{I} and PRO-1\% for the three different preprocessing setups, values in \%. Grid-based normals are the default of \method, plane-fitting normals + background removal is the default of CMDS-AD.}
\label{tab:abl_prepro_cmdsad}
\resizebox{\linewidth}{!}{
\begin{tabular}{lcccccc}
\toprule
\multirow{2}{*}{Class} & \multicolumn{2}{c}{\shortstack{grid normals}} & \multicolumn{2}{c}{\shortstack{grid normals \\ + plane removal}} & \multicolumn{2}{c}{\shortstack{plane-fitted normals \\ + plane removal}} \\
\cmidrule(lr){2-3}\cmidrule(lr){4-5}\cmidrule(lr){6-7}
& ROC\textsuperscript{I} & PRO-1\% & ROC\textsuperscript{I} & PRO-1\% & ROC\textsuperscript{I} & PRO-1\% \\
\midrule
                 tire & 68.1 & 21.2 & 63.8 & 34.2 & 69.0 & 36.6 \\
                 dowel & 65.5 & 20.3 & 55.3 & 21.7 & 52.1 & 22.7 \\
           cable gland & 69.3 & 24.0 & 72.6 & 28.2 & 70.6 & 29.8 \\
                 peach & 94.7 & 47.4 & 91.0 & 48.2 & 94.1 & 48.2 \\
                  foam & 88.3 & 30.0 & 92.2 & 36.6 & 93.8 & 35.5 \\
                 bagel & 98.0 & 42.7 & 98.1 & 45.9 & 98.8 & 45.6 \\
                cookie & 91.7 & 36.2 & 97.3 & 41.9 & 91.2 & 41.9 \\
                carrot & 91.4 & 46.7 & 96.8 & 48.5 & 96.6 & 48.9 \\
                  rope & 91.0 & 35.5 & 87.1 & 39.8 & 68.2 & 31.4 \\
                potato & 91.9 & 47.6 & 94.9 & 47.5 & 90.3 & 47.8 \\
\midrule
         \textbf{Mean} & 85.0 & 35.2 & 84.9 & 39.3 & 82.5 & 38.8 \\
\bottomrule
\end{tabular}
}
\end{table}

\section{DiFeMMAD and Dinomaly2 with DINO and DINOv2 Backbones}
In the main paper, we evaluate Dinomaly2~\cite{guo2026dinomaly2unifiedframeworkunsupervised} with a DINO~\cite{Caron_2021_ICCV} backbone for comparability, although it was designed for DINOv2~\cite{oquab2024dinov2}. Here, we evaluate both methods with both backbones, without changing any other hyperparameters. To match the intended input resolution of each encoder, we use $224\times224$ images for DINO and $392\times392$ for DINOv2 (\cref{tab:dino,tab:dinov2}). Each method performs best with its original backbone, and with that backbone it outperforms the other method. Notably, \method shows a smaller performance drop from switching backbone without retuning layer selection than Dinomaly2, although \method uses only one layer (7) instead of eight (3-10). Intuitively, a selection of eight layers should actually be more robust towards switching backbone than only one layer.
Per category, performance gains and losses are not consistent, e.g. for \method, \textit{foam} and \textit{rope} profit from using the DINOv2 backbone, and for Dinomaly2, \textit{peach} is improved by using DINO. This points out that there is still potential for improvement regarding backbone choice and feature selection overall.
\begin{table}[h]
\centering
\caption{Evaluation of \method and Dinomaly2 \cite{guo2026dinomaly2unifiedframeworkunsupervised} on MVTec 3D-AD 4-shot multi-class,  using DINO \cite{Caron_2021_ICCV} backbone.}
\label{tab:dino}
\small
\setlength{\tabcolsep}{6pt}
\begin{tabular}{lcccc}
\toprule
 & \multicolumn{2}{c}{DiFeMMAD} & \multicolumn{2}{c}{Dinomaly2} \\
\cmidrule(lr){2-3} \cmidrule(lr){4-5}
Class & ROC\textsuperscript{I} & PRO-1\% & ROC\textsuperscript{I} & PRO-1\% \\
\midrule
bagel & 92.3 & 59.5 & 94.9 & 71.9 \\
cable gland & 79.5 & 35.9 & 64.3 & 11.6 \\
carrot & 94.7 & 85.2 & 86.2 & 76.3 \\
cookie & 92.3 & 59.6 & 83.5 & 54.9 \\
dowel & 74.0 & 36.6 & 66.0 & 11.6 \\
foam & 89.4 & 62.5 & 82.9 & 44.3 \\
peach & 87.9 & 65.8 & 96.1 & 80.2 \\
potato & 98.2 & 85.5 & 81.8 & 72.9 \\
rope & 97.1 & 65.7 & 96.5 & 62.0 \\
tire & 68.9 & 48.8 & 68.7 & 51.3 \\
\midrule
\textbf{Mean} & \textbf{87.4} & \textbf{60.5} & \textbf{82.1} & \textbf{53.7} \\
\bottomrule
\end{tabular}
\end{table}

\begin{table}[h]
\centering
\caption{Evaluation of DiFeMMAD and Dinomaly2 on MVTec 3D-AD 4-shot multi-class, with DINOv2 \cite{oquab2024dinov2} backbone and image size (392,392).}
\label{tab:dinov2}
\small
\setlength{\tabcolsep}{6pt}
\begin{tabular}{lcccc}
\toprule
 & \multicolumn{2}{c}{DiFeMMAD} & \multicolumn{2}{c}{Dinomaly2} \\
\cmidrule(lr){2-3} \cmidrule(lr){4-5}
Class & ROC\textsuperscript{I} & PRO-1\% & ROC\textsuperscript{I} & PRO-1\% \\
\midrule
bagel & 74.4 & 22.4 & 97.1 & 78.9 \\
cable gland & 66.3 & 28.8 & 77.9 & 22.8 \\
carrot & 92.3 & 80.3 & 97.7 & 88.5 \\
cookie & 86.7 & 57.8 & 89.1 & 67.8 \\
dowel & 69.0 & 31.6 & 71.2 & 21.8 \\
foam & 100.0 & 89.7 & 91.2 & 70.2 \\
peach & 83.0 & 54.9 & 84.9 & 82.2 \\
potato & 93.2 & 82.5 & 88.5 & 84.7 \\
rope & 100.0 & 77.3 & 99.9 & 73.3 \\
tire & 81.7 & 56.1 & 86.0 & 65.5 \\
\midrule
\textbf{Mean} & \textbf{84.7} & \textbf{58.1} & \textbf{88.4} & \textbf{65.6} \\
\bottomrule
\end{tabular}
\end{table}

\section{Hyperparameter Stability}
\begin{figure*}
    \centering
    \begin{subfigure}[c]{0.45\textwidth}
        \includegraphics[width=\linewidth]{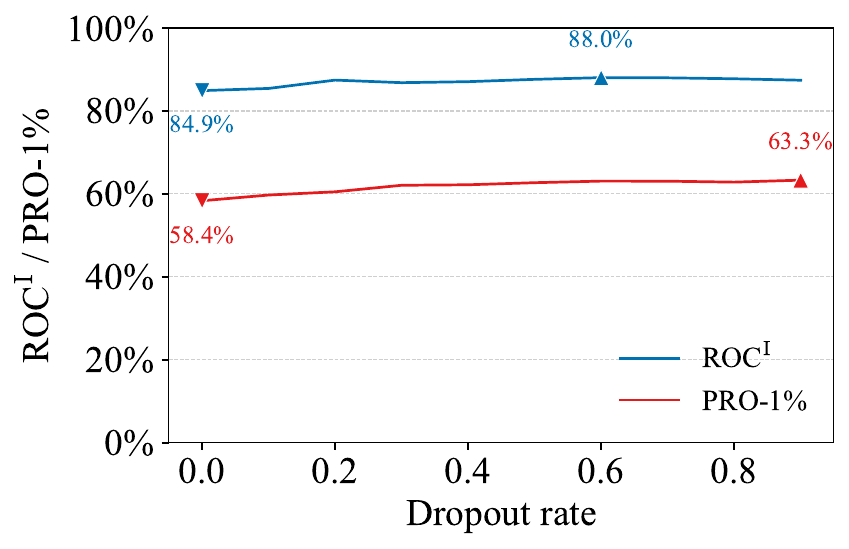}
        \caption{}
    \end{subfigure}
    \hfill
    \begin{subfigure}[c]{0.45\textwidth}
        \includegraphics[width=\linewidth]{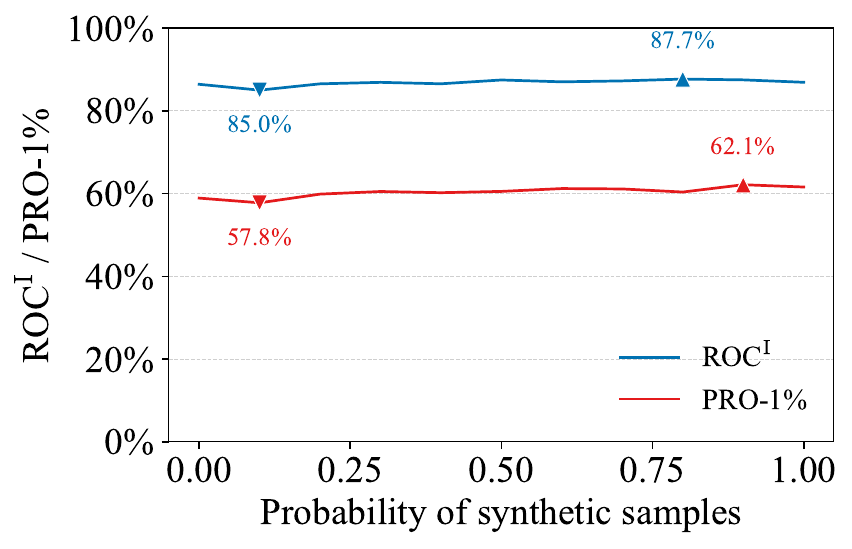}
        \caption{}
    \end{subfigure}
    \hfill
    \begin{subfigure}[c]{0.45\textwidth}
        \includegraphics[width=\linewidth]{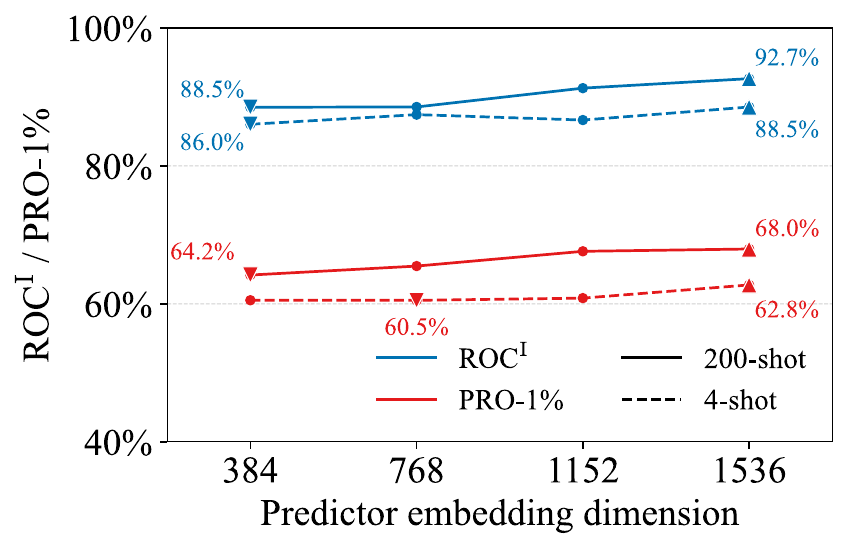}
        \caption{}
    \end{subfigure}
   
    \caption{Ablation studies of major hyperparameters, evaluated by ROC\textsuperscript{I} and PRO-1\%. \textbf{A.} Variation of dropout rate applied to input features \textbf{B.} Variation of the share of training samples to which CutPaste is applied \textbf{C.} Variation of predictor bottleneck dimension on MVTec 3D-AD \cite{bergmann2022mvtec} in the 4-shot and 200-shot setting. Notably, regularization via dropout has a positive effect, while regularization via the bottleneck has a negative effect.}
    \label{fig:ablation_studies_suppl}
\end{figure*}

As mentioned in \Cref{sec:ablation_studies}, we here provide the results of ablating the dropout rate, the probability of multimodal CutPaste application overall, and the intermediate embedding dimension of the predictor in \Cref{fig:ablation_studies_suppl}. The most influential parameter is the dropout rate, which we vary from 0 to 0.9. ROC\textsuperscript{I} and PRO-1\% slightly increase with increasing dropout. The probability of CutPaste application overall shows a slight influence on PRO-1\%. Regarding the embedding dimension, we vary it in both the 4-shot and the 200-shot multi-class scenario. In general, a greater embedding dimension improves results. In the 200-shot setting, this trend is more consistent, while in the 4-shot setting, there is a local maximum at 768 for ROC\textsuperscript{I}, which is also the default setting used in all other experiments. Interestingly, regularization via the dropout improves the results, while regularization via the bottleneck has a mostly negative effect. This points out a compelling direction for future research.

Note that we did not select the best-performing values from these ablations, as this would amount to tuning on the test set. Instead, we adopted the hyperparameters of FoundAD~\cite{ICLR2026_FoundAD} and, where none existed (e.g., the share of modality-separate CutPaste), chose a reasonable default.
\begin{figure*}
    \centering
    \begin{subfigure}[c]{0.45\textwidth}
        \includegraphics[width=\linewidth]{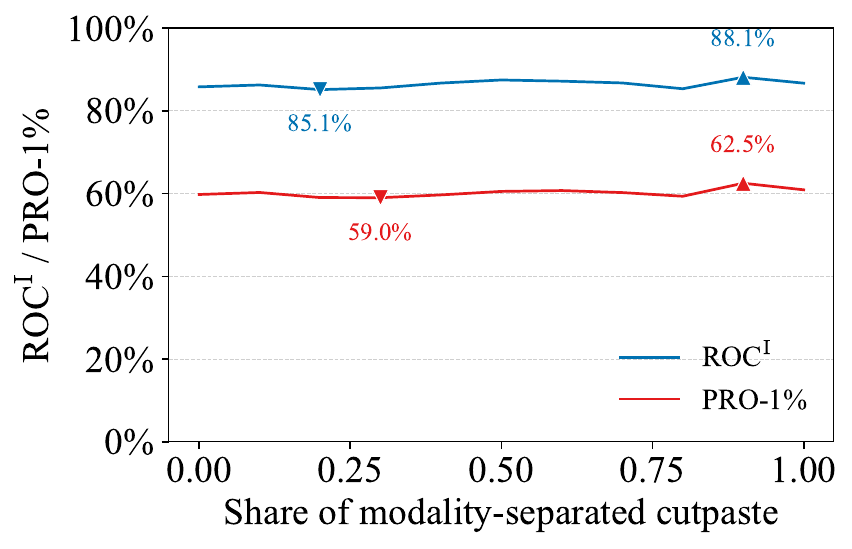}
        \caption{}
    \end{subfigure}
    \hfill
    \begin{subfigure}[c]{0.45\textwidth}
        \includegraphics[width=\linewidth]{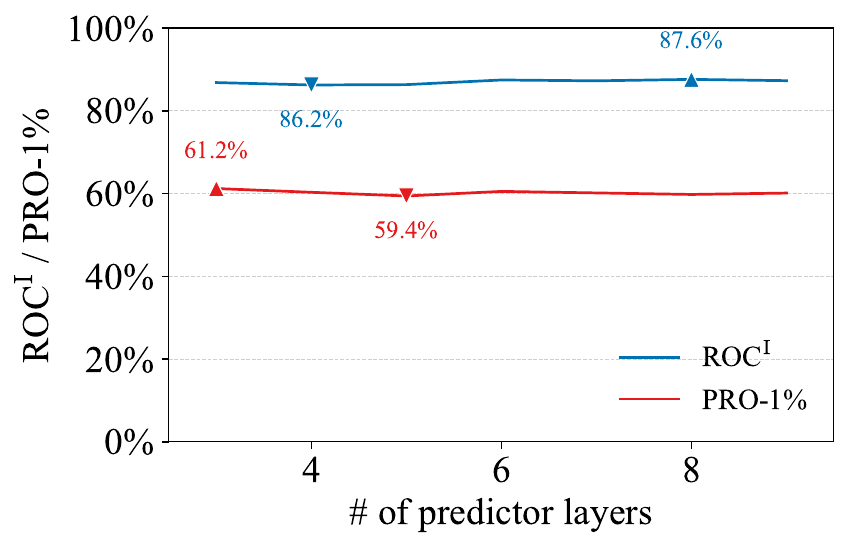}
        \caption{}
    \end{subfigure}
   
    \caption{Ablation studies of major hyperparameters, evaluated by ROC\textsuperscript{I} and PRO-1\%. \textbf{A.} Share of CutPaste synthetic anomalies that is applied at different locations for RGB and Surface Normals \textbf{B.} Variation of predictor transformer layers applied in single-class and multi-class training.}
    \label{fig:ablation_studies_suppl_2}
\end{figure*}
Moreover, we ablate modality-separate CutPaste and the number of transformer layers in the predictor, shown in \Cref{fig:ablation_studies_suppl_2}. Both parameters show no visible influence.

\section{Dinomaly2 with Depth and Normals on MVTec 3D-AD and Eyecandies}
Having provided Dinomaly2's \cite{guo2026dinomaly2unifiedframeworkunsupervised} mean results in \Cref{tab:vs_cmds}, we append here the class-wise results in the 4-shot multi-class setting. Scenarios are equal to the main paper, on MVTec 3D-AD \cite{bergmann2022mvtec} we compare in \Cref{tab:delta_mvtec3d} our grid-based color-encoded surface normals with their color-encoded depth images, generated from pruned and morphologically closed point clouds. On Eyecandies \cite{10.1007/978-3-031-26348-4_27}, we compare the color-encoded depth images with color-encoded normals. Eyecandies was not originally evaluated by Dinomaly2; thus, we do not introduce a new dedicated preprocessing pipeline. In both cases, our input works better, with some exceptions (\textit{cookie, potato} (ROC\textsuperscript{I}) and \textit{dowel} (PRO-1\%); \textit{HazelnutTruffle} and \textit{ChocolatePraline} (PRO-1\%) on Eyecandies).

\begin{table}[h]
\centering
\caption{Dinomaly2 \cite{guo2026dinomaly2unifiedframeworkunsupervised} on MVTec 3D-AD: Per-class delta of ROC\textsuperscript{I} and PRO@1\%, their preprocessing (plane removal, morphological closing, conversion to color-encoded depth images) vs. our grid-based surface normals. Positive effects of preprocessing in blue. Negative effects of preprocessing in red}
\label{tab:delta_mvtec3d}
\begin{tabular}{lcccc}
\toprule
\multirow{2}{*}{Class} & \multicolumn{2}{c}{ROC\textsuperscript{I}} & \multicolumn{2}{c}{PRO-1\%} \\
\cmidrule(lr){2-3}\cmidrule(lr){4-5}
& Raw & $\Delta$ & Raw & $\Delta$ \\
\midrule
               foam  & 82.9  & \cellcolor[rgb]{0.932 0.495 0.450} $-14.4$  & 44.3  & \cellcolor[rgb]{0.905 0.298 0.235} $-26.2$ \\
               tire  & 68.7  & \cellcolor[rgb]{0.948 0.616 0.582} $-10.9$  & 51.3  & \cellcolor[rgb]{0.910 0.333 0.274} $-19.0$ \\
              dowel  & 66.0  & \cellcolor[rgb]{0.956 0.677 0.648} $-9.2$  & 11.6  & \cellcolor[rgb]{0.630 0.726 0.865} $+9.2$ \\
        cable gland  & 64.3  & \cellcolor[rgb]{0.968 0.760 0.738} $-6.8$  & 11.6  & \cellcolor[rgb]{0.968 0.761 0.739} $-6.8$ \\
              bagel  & 94.9  & \cellcolor[rgb]{0.968 0.761 0.739} $-6.8$  & 71.9  & \cellcolor[rgb]{0.975 0.813 0.796} $-5.3$ \\
             carrot  & 86.2  & \cellcolor[rgb]{0.984 0.884 0.873} $-3.3$  & 76.3  & \cellcolor[rgb]{0.949 0.625 0.592} $-10.7$ \\
               rope  & 96.5  & \cellcolor[rgb]{0.988 0.914 0.906} $-2.4$  & 62.0  & \cellcolor[rgb]{0.982 0.866 0.854} $-3.8$ \\
              peach  & 96.1  & \cellcolor[rgb]{0.996 0.971 0.968} $-0.8$  & 80.2  & \cellcolor[rgb]{0.994 0.957 0.953} $-1.2$ \\
             potato  & 81.8  & \cellcolor[rgb]{0.862 0.898 0.950} $+3.4$  & 72.9  & \cellcolor[rgb]{0.988 0.912 0.904} $-2.5$ \\
             cookie  & 83.5  & \cellcolor[rgb]{0.480 0.614 0.811} $+12.9$  & 54.9  & \cellcolor[rgb]{0.331 0.503 0.756} $+16.6$ \\
\midrule
      \textbf{Mean}  & 82.1  & \cellcolor[rgb]{0.982 0.865 0.853} $-3.9$  & 53.7  & \cellcolor[rgb]{0.976 0.825 0.809} $-5.0$ \\
\bottomrule
\end{tabular}
\end{table}

\begin{table}[h]
\centering
\caption{Dinomaly2 \cite{guo2026dinomaly2unifiedframeworkunsupervised} on Eyecandies: Per-class delta of ROC\textsuperscript{I} and PRO@1\%, Eyecandies surface normals vs. color-encoded Eyecandies depth images. Positive effects of using depth images in blue. Negative effects of using depth images in red.}
\label{tab:delta_eyecandies}
\resizebox{\linewidth}{!}{
\begin{tabular}{lcccc}
\toprule
\multirow{2}{*}{Class} & \multicolumn{2}{c}{ROC\textsuperscript{I}} & \multicolumn{2}{c}{PRO-1\%} \\
\cmidrule(lr){2-3}\cmidrule(lr){4-5}
& Normals & $\Delta$ & Normals & $\Delta$ \\
\midrule
Gummy Bear  & 85.4  & \cellcolor[rgb]{0.931 0.494 0.448} $-14.4$  & 66.8  & \cellcolor[rgb]{0.905 0.298 0.235} $-36.8$ \\
Licorice Sandwich  & 86.2  & \cellcolor[rgb]{0.966 0.747 0.725} $-7.2$  & 59.7  & \cellcolor[rgb]{0.905 0.298 0.235} $-22.1$ \\
Candy Cane  & 46.9  & \cellcolor[rgb]{0.967 0.753 0.731} $-7.0$  & 28.9  & \cellcolor[rgb]{0.931 0.493 0.448} $-14.4$ \\
Chocolate Praline  & 87.8  & \cellcolor[rgb]{0.969 0.770 0.749} $-6.6$  & 23.4  & \cellcolor[rgb]{0.472 0.608 0.808} $+13.1$ \\
Marshmallow  & 98.7  & \cellcolor[rgb]{0.973 0.798 0.780} $-5.8$  & 75.4  & \cellcolor[rgb]{0.977 0.827 0.811} $-4.9$ \\
Chocolate Cookie  & 67.7  & \cellcolor[rgb]{0.989 0.921 0.914} $-2.2$  & 45.5  & \cellcolor[rgb]{0.905 0.298 0.235} $-23.4$ \\
Peppermint Candy  & 100.0  & \cellcolor[rgb]{0.990 0.927 0.920} $-2.1$  & 78.2  & \cellcolor[rgb]{0.965 0.738 0.715} $-7.5$ \\
Confetto  & 97.1  & \cellcolor[rgb]{0.995 0.961 0.957} $-1.1$  & 79.1  & \cellcolor[rgb]{0.996 0.970 0.967} $-0.9$ \\
Lollipop  & 69.8  & \cellcolor[rgb]{0.998 0.987 0.986} $-0.4$  & 29.3  & \cellcolor[rgb]{0.961 0.713 0.687} $-8.2$ \\
Hazelnut Truffle  & 65.1  & \cellcolor[rgb]{0.599 0.702 0.854} $+9.9$  & 13.1  & \cellcolor[rgb]{0.661 0.748 0.877} $+8.4$ \\
\midrule
\textbf{Mean}  & 80.5  & \cellcolor[rgb]{0.982 0.871 0.859} $-3.7$  & 49.9  & \cellcolor[rgb]{0.954 0.661 0.630} $-9.7$ \\
\bottomrule
\end{tabular}
}
\end{table}

\section{Stability of \method with respect to image selection on MVTec 3D-AD and Eyecandies}
For comparability with CMDS-AD, the main paper uses the first $n \in \{1, 2, 4\}$ training images per class. Since the choice of training images can strongly affect few-shot results, we additionally report the mean and standard deviation (std) over 10 random draws on MVTec 3D-AD (\cref{tab:mvtec3d_1shot,tab:mvtec3d_2shot,tab:mvtec3d_4shot}) and Eyecandies (\cref{tab:eyecandies_1shot,tab:eyecandies_2shot,tab:eyecandies_4shot}).
On MVTec 3D-AD, there is a clear trend of decreasing std with increasing shots. On Eyecandies, the 2-shot scenario has a higher std than the 1- and 4-shot scenarios.

\begin{table}[t]
\centering
\caption{\method on MVTec 3D-AD, 1-shot multi-class setting: Metric values are reported as \emph{mean$\pm$std} over 10 random draws of the few-shot training images.}
\label{tab:mvtec3d_1shot}
\resizebox{\linewidth}{!}{
\begin{tabular}{lcccc}
\toprule
\multirow{2}{*}{\textbf{Class}} & \textbf{ROC\textsuperscript{I}} & \textbf{ROC\textsuperscript{P}} & \textbf{PRO-} & \textbf{PRO-} \\
 &  &  & \textbf{30\%} & \textbf{1\%} \\
\midrule
Bagel & 87.0\%$\pm$9.7\% & 99.0\%$\pm$0.3\% & 96.4\%$\pm$1.5\% & 56.6\%$\pm$13.5\% \\
Cable Gland & 60.7\%$\pm$7.2\% & 94.3\%$\pm$0.9\% & 82.4\%$\pm$2.8\% & 14.8\%$\pm$7.6\% \\
Carrot & 86.4\%$\pm$7.1\% & 99.6\%$\pm$0.1\% & 98.8\%$\pm$0.4\% & 74.6\%$\pm$8.1\% \\
Cookie & 77.6\%$\pm$6.1\% & 97.3\%$\pm$0.4\% & 93.5\%$\pm$0.9\% & 47.8\%$\pm$6.7\% \\
Dowel & 53.7\%$\pm$3.6\% & 97.1\%$\pm$0.2\% & 89.2\%$\pm$0.6\% & 21.4\%$\pm$3.6\% \\
Foam & 78.1\%$\pm$6.1\% & 95.4\%$\pm$1.8\% & 84.1\%$\pm$6.0\% & 40.6\%$\pm$11.8\% \\
Peach & 78.3\%$\pm$8.7\% & 99.2\%$\pm$0.2\% & 97.1\%$\pm$0.9\% & 51.4\%$\pm$9.8\% \\
Potato & 80.3\%$\pm$6.5\% & 99.7\%$\pm$0.1\% & 98.8\%$\pm$0.4\% & 74.8\%$\pm$6.8\% \\
Rope & 93.1\%$\pm$4.2\% & 96.8\%$\pm$1.6\% & 89.5\%$\pm$4.5\% & 54.1\%$\pm$6.7\% \\
Tire & 69.8\%$\pm$2.3\% & 96.5\%$\pm$1.2\% & 87.2\%$\pm$4.6\% & 30.8\%$\pm$5.8\% \\
\midrule
\textbf{Mean} & 76.5\%$\pm$3.4\% & 97.5\%$\pm$0.6\% & 91.7\%$\pm$1.8\% & 46.7\%$\pm$5.5\% \\
\bottomrule
\end{tabular}
}
\end{table}

\begin{table}[h]
\centering
\caption{\method on MVTec 3D-AD, 2-shot multi-class setting: Metric values are reported as \emph{mean$\pm$std} over 10 random draws of the few-shot training images.}
\label{tab:mvtec3d_2shot}
\resizebox{\linewidth}{!}{
\begin{tabular}{lcccc}
\toprule
\multirow{2}{*}{\textbf{Class}} & \textbf{ROC\textsuperscript{I}} & \textbf{ROC\textsuperscript{P}} & \textbf{PRO-} & \textbf{PRO-} \\
 &  &  & \textbf{30\%} & \textbf{1\%} \\
\midrule
Bagel & 92.8\%$\pm$4.8\% & 99.3\%$\pm$0.2\% & 97.3\%$\pm$0.8\% & 61.0\%$\pm$7.9\% \\
Cable Gland & 64.8\%$\pm$6.9\% & 94.9\%$\pm$0.8\% & 83.9\%$\pm$2.4\% & 16.6\%$\pm$9.2\% \\
Carrot & 95.4\%$\pm$1.9\% & 99.8\%$\pm$0.0\% & 99.4\%$\pm$0.1\% & 84.9\%$\pm$1.6\% \\
Cookie & 85.9\%$\pm$5.0\% & 97.9\%$\pm$0.2\% & 95.1\%$\pm$0.6\% & 54.2\%$\pm$4.9\% \\
Dowel & 65.1\%$\pm$6.7\% & 97.8\%$\pm$0.2\% & 91.5\%$\pm$0.8\% & 31.3\%$\pm$5.7\% \\
Foam & 84.6\%$\pm$3.8\% & 98.2\%$\pm$0.7\% & 93.2\%$\pm$2.4\% & 55.9\%$\pm$7.2\% \\
Peach & 86.0\%$\pm$6.1\% & 99.5\%$\pm$0.2\% & 98.1\%$\pm$0.8\% & 62.9\%$\pm$9.6\% \\
Potato & 91.4\%$\pm$3.0\% & 99.8\%$\pm$0.1\% & 99.2\%$\pm$0.2\% & 79.8\%$\pm$4.3\% \\
Rope & 98.1\%$\pm$0.3\% & 99.2\%$\pm$0.3\% & 96.8\%$\pm$1.2\% & 64.1\%$\pm$1.8\% \\
Tire & 67.6\%$\pm$7.6\% & 97.9\%$\pm$0.3\% & 92.2\%$\pm$1.4\% & 40.0\%$\pm$5.2\% \\
\midrule
\textbf{Mean} & 83.2\%$\pm$1.2\% & 98.4\%$\pm$0.1\% & 94.7\%$\pm$0.4\% & 55.1\%$\pm$1.6\% \\
\bottomrule
\end{tabular}
}
\end{table}

\begin{table}[h]
\centering
\caption{\method on MVTec 3D-AD, 4-shot multi-class setting: Metric values are reported as \emph{mean$\pm$std} over 10 random draws of the few-shot training images.}
\label{tab:mvtec3d_4shot}
\resizebox{\linewidth}{!}{
\begin{tabular}{lcccc}
\toprule
\multirow{2}{*}{\textbf{Class}} & \textbf{ROC\textsuperscript{I}} & \textbf{ROC\textsuperscript{P}} & \textbf{PRO-} & \textbf{PRO-} \\
 &  &  & \textbf{30\%} & \textbf{1\%} \\
\midrule
Bagel & 92.7\%$\pm$3.0\% & 99.4\%$\pm$0.1\% & 97.3\%$\pm$0.6\% & 55.6\%$\pm$7.4\% \\
Cable Gland & 70.4\%$\pm$2.7\% & 96.2\%$\pm$0.6\% & 88.2\%$\pm$1.7\% & 27.8\%$\pm$5.3\% \\
Carrot & 95.8\%$\pm$1.7\% & 99.8\%$\pm$0.0\% & 99.4\%$\pm$0.1\% & 84.9\%$\pm$1.6\% \\
Cookie & 90.4\%$\pm$2.4\% & 98.3\%$\pm$0.1\% & 95.8\%$\pm$0.5\% & 57.2\%$\pm$3.9\% \\
Dowel & 71.8\%$\pm$3.3\% & 98.5\%$\pm$0.3\% & 93.9\%$\pm$1.2\% & 38.7\%$\pm$6.4\% \\
Foam & 88.7\%$\pm$2.3\% & 99.0\%$\pm$0.1\% & 96.0\%$\pm$0.5\% & 64.5\%$\pm$4.0\% \\
Peach & 87.8\%$\pm$5.5\% & 99.5\%$\pm$0.2\% & 98.2\%$\pm$0.9\% & 63.1\%$\pm$10.8\% \\
Potato & 94.8\%$\pm$2.0\% & 99.8\%$\pm$0.0\% & 99.2\%$\pm$0.2\% & 81.2\%$\pm$3.3\% \\
Rope & 98.5\%$\pm$0.3\% & 99.4\%$\pm$0.0\% & 97.5\%$\pm$0.2\% & 64.9\%$\pm$0.8\% \\
Tire & 68.8\%$\pm$6.3\% & 98.4\%$\pm$0.2\% & 93.5\%$\pm$0.9\% & 45.1\%$\pm$5.7\% \\
\midrule
\textbf{Mean} & 86.0\%$\pm$1.1\% & 98.8\%$\pm$0.1\% & 95.9\%$\pm$0.2\% & 58.3\%$\pm$1.9\% \\
\bottomrule
\end{tabular}
}
\end{table}

\begin{table}[h]
\centering
\caption{\method on Eyecandies, 1-shot multi-class setting: Metric values are reported as \emph{mean$\pm$std} over 10 random draws of the few-shot training images.}
\label{tab:eyecandies_1shot}
\resizebox{\linewidth}{!}{
\begin{tabular}{lcccc}
\toprule
\multirow{2}{*}{\textbf{Class}} & \textbf{ROC\textsuperscript{I}} & \textbf{ROC\textsuperscript{P}} & \textbf{PRO-} & \textbf{PRO-} \\
 &  &  & \textbf{30\%} & \textbf{1\%} \\
\midrule
Candy Cane & 56.8\%$\pm$8.3\% & 97.1\%$\pm$0.3\% & 90.0\%$\pm$1.3\% & 21.2\%$\pm$4.4\% \\
Chocolate Cookie & 79.0\%$\pm$6.2\% & 97.7\%$\pm$0.3\% & 90.1\%$\pm$1.7\% & 40.1\%$\pm$9.1\% \\
Chocolate Praline & 84.8\%$\pm$7.1\% & 95.0\%$\pm$0.9\% & 82.4\%$\pm$4.0\% & 29.9\%$\pm$11.2\% \\
Confetto & 94.9\%$\pm$1.5\% & 99.7\%$\pm$0.0\% & 98.7\%$\pm$0.2\% & 79.4\%$\pm$0.6\% \\
Gummy Bear & 89.7\%$\pm$3.2\% & 95.7\%$\pm$0.7\% & 90.5\%$\pm$0.9\% & 66.9\%$\pm$1.0\% \\
Hazelnut Truffle & 79.9\%$\pm$5.1\% & 91.3\%$\pm$1.2\% & 61.8\%$\pm$2.1\% & 19.5\%$\pm$3.0\% \\
Licorice Sandwich & 92.2\%$\pm$2.2\% & 98.3\%$\pm$0.4\% & 91.9\%$\pm$2.1\% & 61.0\%$\pm$2.1\% \\
Lollipop & 71.7\%$\pm$7.8\% & 97.6\%$\pm$0.3\% & 87.9\%$\pm$0.9\% & 29.7\%$\pm$2.7\% \\
Marshmallow & 99.4\%$\pm$0.9\% & 99.4\%$\pm$0.1\% & 97.6\%$\pm$0.3\% & 77.9\%$\pm$1.2\% \\
Peppermint Candy & 95.8\%$\pm$1.8\% & 99.2\%$\pm$0.3\% & 96.9\%$\pm$1.2\% & 78.7\%$\pm$1.4\% \\
\midrule
\textbf{Mean} & 84.4\%$\pm$1.4\% & 97.1\%$\pm$0.2\% & 88.8\%$\pm$0.5\% & 50.4\%$\pm$1.4\% \\
\bottomrule
\end{tabular}
}
\end{table}

\begin{table}[h]
\centering
\caption{\method on Eyecandies, 2-shot multi-class setting: Metric values are reported as \emph{mean$\pm$std} over 10 random draws of the few-shot training images.}
\label{tab:eyecandies_2shot}
\resizebox{\linewidth}{!}{
\begin{tabular}{lcccc}
\toprule
\multirow{2}{*}{\textbf{Class}} & \textbf{ROC\textsuperscript{I}} & \textbf{ROC\textsuperscript{P}} & \textbf{PRO-} & \textbf{PRO-} \\
 &  &  & \textbf{30\%} & \textbf{1\%} \\
\midrule
Candy Cane & 55.6\%$\pm$6.8\% & 97.4\%$\pm$0.2\% & 90.8\%$\pm$1.4\% & 22.4\%$\pm$3.8\% \\
Chocolate Cookie & 80.9\%$\pm$5.8\% & 98.1\%$\pm$0.5\% & 91.5\%$\pm$2.0\% & 51.5\%$\pm$9.2\% \\
Chocolate Praline & 88.1\%$\pm$6.2\% & 95.7\%$\pm$1.0\% & 85.2\%$\pm$3.7\% & 37.4\%$\pm$13.0\% \\
Confetto & 95.3\%$\pm$1.3\% & 99.7\%$\pm$0.0\% & 98.8\%$\pm$0.1\% & 80.5\%$\pm$0.7\% \\
Gummy Bear & 90.5\%$\pm$2.5\% & 96.4\%$\pm$0.4\% & 91.8\%$\pm$0.4\% & 68.2\%$\pm$0.8\% \\
Hazelnut Truffle & 78.2\%$\pm$4.6\% & 91.0\%$\pm$1.3\% & 62.3\%$\pm$1.9\% & 23.6\%$\pm$3.0\% \\
Licorice Sandwich & 95.3\%$\pm$1.6\% & 98.6\%$\pm$0.2\% & 93.2\%$\pm$1.3\% & 62.8\%$\pm$2.8\% \\
Lollipop & 73.5\%$\pm$5.9\% & 97.9\%$\pm$0.3\% & 88.7\%$\pm$0.7\% & 32.8\%$\pm$3.5\% \\
Marshmallow & 99.9\%$\pm$0.3\% & 99.6\%$\pm$0.1\% & 98.5\%$\pm$0.6\% & 79.9\%$\pm$2.1\% \\
Peppermint Candy & 96.4\%$\pm$2.5\% & 99.4\%$\pm$0.3\% & 97.5\%$\pm$1.3\% & 79.2\%$\pm$1.4\% \\
\midrule
\textbf{Mean} & 85.4\%$\pm$1.9\% & 97.4\%$\pm$0.2\% & 89.8\%$\pm$0.6\% & 53.8\%$\pm$2.0\% \\
\bottomrule
\end{tabular}
}
\end{table}

\begin{table}[t]
\centering
\caption{\method on Eyecandies, 4-shot multi-class setting: Metric values are reported as \emph{mean$\pm$std} over 10 random draws of the few-shot training images.}
\label{tab:eyecandies_4shot}
\resizebox{\linewidth}{!}{
\begin{tabular}{lcccc}
\toprule
\multirow{2}{*}{\textbf{Class}} & \textbf{ROC\textsuperscript{I}} & \textbf{ROC\textsuperscript{P}} & \textbf{PRO-} & \textbf{PRO-} \\
 &  &  & \textbf{30\%} & \textbf{1\%} \\
\midrule
Candy Cane & 61.7\%$\pm$6.6\% & 97.7\%$\pm$0.1\% & 91.9\%$\pm$0.6\% & 26.1\%$\pm$3.5\% \\
Chocolate Cookie & 87.8\%$\pm$3.9\% & 98.5\%$\pm$0.2\% & 93.1\%$\pm$0.8\% & 62.1\%$\pm$2.9\% \\
Chocolate Praline & 93.6\%$\pm$2.8\% & 96.7\%$\pm$0.9\% & 89.2\%$\pm$3.4\% & 49.4\%$\pm$10.4\% \\
Confetto & 96.8\%$\pm$1.4\% & 99.7\%$\pm$0.0\% & 98.8\%$\pm$0.1\% & 81.2\%$\pm$0.3\% \\
Gummy Bear & 90.4\%$\pm$1.9\% & 96.7\%$\pm$0.3\% & 92.7\%$\pm$0.5\% & 68.4\%$\pm$0.6\% \\
Hazelnut Truffle & 76.2\%$\pm$5.5\% & 91.0\%$\pm$1.2\% & 63.8\%$\pm$1.8\% & 27.5\%$\pm$2.3\% \\
Licorice Sandwich & 96.4\%$\pm$0.7\% & 98.7\%$\pm$0.1\% & 93.6\%$\pm$0.7\% & 64.7\%$\pm$1.3\% \\
Lollipop & 81.1\%$\pm$2.2\% & 98.4\%$\pm$0.2\% & 91.1\%$\pm$1.0\% & 37.8\%$\pm$4.0\% \\
Marshmallow & 100.0\%$\pm$0.0\% & 99.8\%$\pm$0.1\% & 99.0\%$\pm$0.3\% & 81.1\%$\pm$0.9\% \\
Peppermint Candy & 98.4\%$\pm$1.1\% & 99.5\%$\pm$0.1\% & 98.1\%$\pm$0.5\% & 80.2\%$\pm$0.6\% \\
\midrule
\textbf{Mean} & 88.3\%$\pm$1.2\% & 97.7\%$\pm$0.2\% & 91.1\%$\pm$0.5\% & 57.9\%$\pm$1.2\% \\
\bottomrule
\end{tabular}
}
\end{table}

\section{Multi-Dataset Training}
Finally, we test whether \method extends to a broader multi-class setting by training jointly on MVTec 3D-AD \cite{bergmann2022mvtec} and Eyecandies \cite{10.1007/978-3-031-26348-4_27}. 
This changes both the background (black vs. green plane) and the 3D sensor characteristics (real point-cloud artifacts vs. clean synthetic normals), so we compare joint training with separate training. Additionally, we include UniMMAD's \cite{Zhao_2026_CVPR_UniMMAD} results in two variants: the original as reported in their paper, and our reproduction using only our training data, which comprises MVTec 3D-AD and Eyecandies, omits preprocessing on MVTec 3D-AD, and uses surface normal images instead of depth images. To match UniMMAD's evaluation scenario without data scarcity, we use 200 shots per class, which is the smallest number of shots per class in MVTec 3D-AD over all classes.

\begin{table*}[tbp]
    \centering
    \caption{Comparison of \method and UniMMAD \cite{Zhao_2026_CVPR_UniMMAD} in a multi-dataset setting on an accumulation of MVTec 3D-AD and Eyecandies. $\dagger$ denotes models trained on MVTec 3D-AD, $\ddagger$ denotes models trained on Eyecandies. UniMMAD*: original results (9 datasets, preprocessed point clouds). UniMMAD**: our reproduction on raw MVTec 3D-AD + Eyecandies with surface normals.  \textbf{Bold} indicates the best performance, \underline{underlined} second best.}
    \renewcommand{\arraystretch}{1.15}
    \small
    \begin{tabular}{lcccccccc}
        \toprule
        Method 
        & \multicolumn{4}{c}{MVTec 3D-AD} 
        & \multicolumn{4}{c}{Eyecandies} \\
        \cmidrule(lr){2-5}\cmidrule(lr){6-9}
        & \textbf{ROC\textsuperscript{I}} & \textbf{ROC\textsuperscript{P}} & \textbf{PRO-30\%} & \textbf{PRO-1\%} 
        & \textbf{ROC\textsuperscript{I}} & \textbf{ROC\textsuperscript{P}} & \textbf{PRO-30\%} & \textbf{PRO-1\%} \\
        \midrule
        UniMMAD\cite{Zhao_2026_CVPR_UniMMAD}$^{*}$ & \underline{92.5} & 99.0 & 95.9& -- & 85.5& 96.9 & 89.2 & --\\
        \midrule
        UniMMAD\cite{Zhao_2026_CVPR_UniMMAD}$^{**}\dagger\ddagger$ & \textbf{94.2} & \textbf{99.3}& \textbf{97.1} & 62.0 & \underline{90.0} & \textbf{98.0} & \textbf{93.4} & 60.0 \\
        \method$\dagger\ddagger$ & 89.2 & 99.0 & 96.7 & \textbf{66.0} & 86.9 & 97.9 & 92.3 & \underline{60.8}\\
        \method$\dagger$ &88.6 &\underline{99.1} &\underline{97.0} &\underline{65.5} &--&--&--&--\\
        \method$\ddagger$ &--&--&--&--&\textbf{91.1}&\textbf{98.0}&\underline{92.9}&\textbf{63.8} \\
        \bottomrule
    \end{tabular}
    \label{tab:unimmad}
\end{table*}
Comparing the methods only in the multi-dataset setting, UniMMAD clearly outperforms \method regarding classification accuracy, while performing on par regarding segmentation. However, specifically in PRO-1\%, \method outperforms UniMMAD. Additionally, recalling \Cref{fig:ablation_studies_suppl}, it is generally possible to also match the ROC\textsuperscript{I} scores of UniMMAD by increasing the predictor embedding dimension. Taking also the single-dataset scenarios of \method into account, metrics of \method are similar between the multi-dataset setting and the single-dataset setting, with a slight advantage on Eyecandies for the single-dataset setting. This shows that \method is quite robust with respect to greater variance in its training data regarding the background and the 3D sensor data.

\end{document}